\documentclass{article}

\usepackage{microtype}
\usepackage{graphicx}
\usepackage{subcaption}
\usepackage{booktabs}
\usepackage{multirow}
\usepackage{xcolor}
\usepackage{hyperref}
\usepackage{float}
\usepackage{array}

\usepackage[accepted]{icml2026}
\usepackage{amsmath}
\usepackage{amssymb}
\usepackage{mathtools}
\usepackage{amsthm}
\usepackage[capitalize,noabbrev]{cleveref}

\newcommand{\cmark}{\ensuremath{\checkmark}}
\newcommand{\xmark}{\ensuremath{\times}}

\icmltitlerunning{Synthetic Physics as Supervision for VLMs}

\begin{document}
\raggedbottom
\twocolumn[
\icmltitle{Synthetic Physics as Supervision:\\
           Learning Real-World Physical Reasoning in Vision-Language Models}
\icmlsetsymbol{equal}{*}
\begin{icmlauthorlist}
  \icmlauthor{Swastik R}{iiitr}
  \icmlauthor{Natesha B V}{iiitr}
\end{icmlauthorlist}
\icmlaffiliation{iiitr}{Department of Computer Science and Engineering,
  Indian Institute of Information Technology Raichur, Raichur,
  Karnataka, India}
\icmlcorrespondingauthor{Swastik R}{cs23b1075@iiitr.ac.in}
\icmlcorrespondingauthor{Natesha B V}{nateshbv@iiitr.ac.in}

\vskip 0.3in
]
\printAffiliationsAndNotice{}

\begin{abstract}
Vision-language models (VLMs) remain unreliable on visually grounded
physics reasoning in real-world media, and human-labelled physics
supervision is expensive. We study whether \emph{synthetic}
simulator scenes alone can supply an effective training signal. We
fine-tune Qwen3-VL-30B on $14{,}597$ rigid-body and fluid scenes
with free-text answers read directly from simulator state,
with no human annotation and no local GPU required. On PhysBench Test
($n{=}9{,}786$), this synthetic-only supervised fine-tuning (SFT)
lifts accuracy from $40.7\%$ to $47.6\%$ (a $+6.9$ percentage-point,
or $+6.9$pp, gain), improves $27/39$ subtasks, and yields a
$+20.1$pp gain on the Scene domain. A follow-up Group Relative
Policy Optimization (GRPO) stage with simulator-verifiable rewards
preserves this aggregate gain ($+7.0$pp over baseline) while adding
targeted improvements
on the un-trained \texttt{general:relationships} domain, and a
data-fidelity probe at both stages shows the gains track the
physical quality of the synthetic signal. On a vision-essential
ScienceQA-Physics probe, prior textbook-physics ability shows
\emph{no statistically significant degradation} at this sample size
(directional $-4.5$pp gap, $p{=}0.09$; the probe is underpowered
and does not rule out a small drop). The full pipeline costs under \$30 in hosted-API
credits, providing evidence that synthetic physics is a practical and
reproducible supervision signal for grounded visual reasoning in
VLMs.
\end{abstract}

\section{Introduction}
\label{sec:intro}

Modern vision-language models (VLMs) achieve strong results on
broad multimodal benchmarks but remain unreliable on
\emph{physics-grounded} visual reasoning such as predicting whether a stack
will topple, which of two fluids is more viscous, or where a rolling
ball will end up. Closing this gap with human-labelled physics data
is expensive: annotation requires domain expertise and scales poorly.
Existing physics-VLM benchmarks such as
PhysBench~\cite{physbench2024}, SeePhys~\cite{seephys2025}, and
PhysReason~\cite{physreason2025} also report a long tail of subtasks
where even frontier models leave substantial headroom. This bottleneck
motivates a methodological question: can a VLM learn physics from
a sandbox? We fine-tune on synthetic scenes
of coloured boxes, spheres, and cylinders interacting in a
simulator, then test on PhysBench real-world photos and videos.
The source data is deliberately stripped down (geometric objects,
minimal visual detail, no people, no clutter), while the target
data is naturalistic and visually complex. If PhysBench accuracy
improves, that is consistent with learning transferable physical
regularities rather than matching synthetic appearance.

Concretely, we ask three connected questions. First, can a VLM
acquire grounded physical reasoning purely from synthetic simulator
scenes, with answers derived from simulator state and no
human-annotated physics labels? Second, do such gains transfer from
a deliberately toy training distribution to in-the-wild real-world
benchmark imagery? Third, can synthetic supervision deliver this
capability \emph{without} narrowing the model into a domain
specialist, i.e.\ does the resulting VLM retain its prior,
non-physics abilities? We instantiate this as a low-cost,
reproducible recipe and ask: what is the cheapest training signal
that materially improves real-world visual physics reasoning in a
strong VLM? On PhysBench~\cite{physbench2024}, our synthetic-only supervised fine-tuning (SFT) of
Qwen3-VL-30B~\cite{qwen3vl2025} improves accuracy by
$+6.9$ percentage-point (pp) with broad subtask coverage; ScienceQA-Physics shows no
statistically significant degradation of prior textbook ability
(directional drop, underpowered probe; \S\ref{sec:transfer}). The full method (data, stages, rewards)
and per-domain, per-mode results follow in
Sections~\ref{sec:method}--\ref{sec:analysis}.

\paragraph{Contributions.}
\begin{itemize}\itemsep0.05em
  \item A reproducible, fully synthetic training pipeline
        ($15{,}797$ scenes used in training: $14{,}597$ for SFT and
        $1{,}200$ for GRPO, drawn from a $16{,}617$-scene candidate
        pool after quality filtering, $8$ task families;
        MuJoCo~+~PhiFlow) that uses no human annotation, no
        local GPU, and under $\$30$ of hosted-API credits for all
        training stages combined ($\$4$ to $\$5$ per single SFT
        epoch).
  \item Cross-distribution and cross-format evidence: free-text
        training on synthetic MuJoCo and PhiFlow scenes improves
        PhysBench by $+6.9$pp, and the gain pattern follows the task
        families seen during training. The generated dataset targets a
        selected subset of physics properties with direct and indirect
        links to PhysBench, not all PhysBench classes.
  \item A detailed analysis that separates three effects in the lift:
        format commitment, latent-skill recovery, and physics
        capability gains, showing that most of the net improvement is
        explained by commitment/recovery, with smaller but measurable
        new-capability gains,
        and checking (\S\ref{sec:rescue}) whether the observed gain
        primarily reflects physics competence, not answer-format
        effects.
  \item An item-level comparison of the verifiable-reward (GRPO~R3)
        stage against the preceding SFT stage, showing that GRPO does
        not significantly improve overall accuracy ($+0.08$pp,
        within the Wilson confidence interval (CI)) but redistributes errors across mode and
        domain, with concentrated gains in
        \texttt{general:relationships} and losses in
        \texttt{image\&video:property}; we include the full shift
        pattern in the paper.
  \item A data-fidelity probe at both the SFT and RL stages showing
        that physically accurate fluid supervision improves PhysBench,
        while a deliberately low-fidelity variant causes a drop
        (qualitatively at SFT and by $-1.2$pp/$-1.3$pp at RL),
        providing evidence that transfer is driven by the
        physical quality of the synthetic training signal rather than
        by surface artefacts of the data.
  \item A capability-preservation check on ScienceQA-Physics
        ($n{=}425$, vision-essential K-12 subset) showing that
        synthetic visual-physics SFT does \emph{not} significantly
        degrade prior textbook-physics ability ($z{=}-1.69$,
        $p{=}0.09$, Wilson 95\% CIs overlap), indicating the model
        remains a generalist VLM rather than a narrow domain
        specialist after our training pipeline.
\end{itemize}

\section{Related Work}
\label{sec:related}

\paragraph{Physics benchmarks for VLMs.}
We evaluate on two complementary benchmarks. \textbf{PhysBench}
\cite{physbench2024} provides $9{,}786$ test items across four physics
domains (Property, Relationships, Scene, Dynamics) and three modes
(image-only, image\&video, text-only ``general'') and is in-domain to
our evaluation target while remaining visually out-of-domain from
our synthetic training distribution. \textbf{ScienceQA-Physics}
\cite{scienceqa2022} provides K-12 textbook-style physics QA and
is used as a capability-preservation probe (\S\ref{sec:transfer}).

\paragraph{Synthetic data, intuitive physics, and simulator-derived supervision.}
Synthetic, simulator-rendered scenes have a long history as probes for
visual physics reasoning: IntPhys~\cite{intphys2018} and
Physion~\cite{physion2021} measure intuitive-physics judgments such as object
permanence, support, and dynamics prediction on controlled rigid-body
clips. CLEVRER~\cite{clevrer} introduces collision-event reasoning
from physics-engine rollouts; ContPhy~\cite{contphy2024} extends this
to continuum bodies (cloth, fluid) for video QA; PhysGen~\cite{physgen2024}
uses rigid-body physics to ground image-to-video generation. A
parallel line evaluates whether generated video itself respects
physical laws (VideoPhy~\cite{videophy2024}, PhyWorld~\cite{phyworld2024}).
Closest to our setting, Physics Context Builders (PCBs)~\cite{syntheticvision2024}
fine-tunes a VLM on simulator-generated QA pairs and measures a
stability-prediction probe. We differ in using free-text \texttt{<answer>}
labels read directly from simulator state, in covering both rigid-body
and continuum-fluid scenes, and in measuring transfer on the broader
PhysBench benchmark across 39 subtasks; head-to-head comparison
against PCBs and other physics-aware fine-tunings (e.g.\ physically
grounded VLMs for robotic manipulation~\cite{gao2024physvlm}) on the
same evaluation harness is an important next step. The broader idea of
using physical laws and constraints as a label-free training
signal~\cite{labelfreephysics2017} extends here to instruction-tuned
VLMs, where both rendered frames and the numeric simulator state
are consumed as ground truth, removing caption or QA-pair labeling.

\paragraph{Reinforcement learning with verifiable rewards.}
Recent work on reasoning-LLMs replaces preference-labeled rewards
with programmatically checkable ones (e.g.\ unit tests, exact-match
math answers)~\cite{deepseekr12025,deepseekmath2024}, removing the
dependence on human raters. We adopt
GRPO~\cite{deepseekmath2024}, a critic-free Proximal Policy
Optimization (PPO)~\cite{ppo2017}
variant that estimates per-token advantages from a group of
on-policy roll-outs, because it is sample-efficient and removes
the value-network cost. Concurrent work on REINFORCE-style
reinforcement learning from human feedback
(RLHF)~\cite{rloo2024} reaches similar conclusions about the cost
asymmetry of value-network methods. Our reward is the simulator
state itself, so the verifiable-reward criterion is satisfied
without human preference labels or learned reward models.

\paragraph{Parameter efficient fine-tuning of large VLMs.}
End-to-end fine-tuning of large multi-modal models is typically
expensive in GPU-hours and memory. We use Low-Rank Adaptation (LoRA)~\cite{lora2022} on Qwen3-VL-30B with rank-16 adapters for SFT and rank-64 adapters for GRPO ($\sim 0.4$--$1.7\%$ of backbone parameters), trained on the public Tinker LoRA service in under $12$ wall-clock hours
total across both SFT rounds and the GRPO run.

\section{Method}
\label{sec:method}

\subsection{Synthetic Data Generation: Toy Primitives Only}
\label{sec:data}

The training distribution is deliberately minimalist: every
training scene contains 2-5 geometric primitives (boxes,
spheres, cylinders, capsules) on a uniform background, with random
masses, sizes, colours, initial velocities and lighting. There are no
real-world textures, no humans, no animals, no household objects, and
no scene clutter. The test distribution (PhysBench) is the
opposite, in-the-wild photos and videos of real-world physical
events, people, fluids in containers, mechanical apparatus,
laboratory setups. The cross-distribution gap is large by
construction, whether the model still transfers is what we test.

We generate a candidate pool of $16{,}617$ scenes using two
simulators: $12{,}023$ rigid-body scenes from
MuJoCo~\cite{mujoco2012} (time-to-collision (TTC), projectile trajectory,
pile stability, manipulation, throwing, collision) and $4{,}594$
continuum scenes from PhiFlow~\cite{phiflow2020} (with corrections
to viscosity, direction, and fluid-level estimators). After quality
filtering and de-duplication, $14{,}597$ scenes are used in
training: all $12{,}023$ MuJoCo scenes (SFT R1) plus a
$2{,}574$-scene PhiFlow + categorical-comparison subset (SFT
R2-redo). The remaining PhiFlow scenes were excluded because they did
not pass the Gaussian-density quality check or duplicated existing
direction or viscosity prompts. PhiFlow simulates fluid as discrete
particles; we deposit particle mass onto a $256{\times}256$ density
grid and apply a SciPy Gaussian filter ($\sigma=7$\,px) so the
result reads as a smooth, connected fluid body. Each scene yields
(i) a $1$ to $3$s RGB rollout
sampled at $8$ frames, (ii) a single ``cover'' image, and (iii) all
simulator state variables that constitute the physical ground
truth. From the same simulator state we automatically construct
five categorical comparison families (mass/size, viscosity, level,
direction, count/viewpoint), which together with the two
continuous MuJoCo families (TTC, trajectory) and one stability family
yield \emph{eight} training-task families overall.

For each scene we emit a teacher-forced answer in
\textbf{free-text} form, wrapped in
\texttt{<answer>...</answer>} tags. Discrete tasks use a short
free-text categorical token (e.g.\ \texttt{<answer>left</answer>},
\texttt{<answer>fluid b</answer>}, \texttt{<answer>stable</answer>});
continuous tasks use a numeric scalar (e.g.\ time-to-collision in
seconds, viscosity rank on $[0,1]$). No training answer is in
A/B/C/D format; the model is never shown the multiple-choice
(MCQ) letter convention used by PhysBench evaluation. The supervision is read
directly from simulator state, with no human in the loop.

\begin{table}[t]
\caption{Representative (prompt, ground-truth) pairs from selected
training-task families (we use eight families overall: two
continuous MuJoCo plus six categorical). Prompts are emitted with
the \texttt{<reasoning>...</reasoning><answer>...</answer>} schema
shown; ground-truth answers and rationales are derived directly
from simulator state.}
\label{tab:trainsamples}
\centering
\footnotesize
\begin{tabular}{p{0.95\linewidth}}
\toprule
\textbf{TTC (MuJoCo, continuous):}\\
\textit{Prompt}: ``Two objects are moving in this 0.6-second video.
Object A: purple sphere. Object B: white sphere. When will they
collide? Give seconds from the start of the video.''\\
\textit{GT}: \texttt{<answer>0.78</answer>} (closing speed gives
$0.22$s remaining after clip ends).\\
\midrule
\textbf{Trajectory (MuJoCo, continuous):}\\
\textit{Prompt}: ``Watch this projectile's initial flight (0.3s
shown). Predict the final resting position.''\\
\textit{GT}: \texttt{<answer>x=1.61, y=0.02</answer>} (parabolic
extrapolation from 4-frame clip).\\
\midrule
\textbf{Stability (MuJoCo, categorical):}\\
\textit{Prompt}: ``Analyze this stack: base orange box (0.26\,m),
layer 2 blue sphere (0.18\,m). Will it remain stable or topple?''\\
\textit{GT}: \texttt{<answer>stable</answer>} (max observed
displacement 0.0017\,m).\\
\midrule
\textbf{Fluid direction (PhiFlow, categorical):}\\
\textit{Prompt}: ``A body of fluid (blue) is released. In which
primary direction does the fluid move? Options: left, right, down.''\\
\textit{GT}: \texttt{<answer>left</answer>} (centre-of-mass
displacement $\Delta x{=}{-0.54}$, $\Delta y{=}{-0.34}$\,m).\\
\midrule
\textbf{Fluid viscosity (PhiFlow, categorical):}\\
\textit{Prompt}: ``Fluid A (blue, left) and Fluid B (orange, right)
in the same container. Which is more viscous?''\\
\textit{GT}: \texttt{<answer>fluid b</answer>} (B remains compact
across the sequence; A spreads into curved streams).\\
\bottomrule
\end{tabular}
\end{table}

Table~\ref{tab:trainsamples} shows representative (prompt,
ground-truth) pairs from each of the eight training-task families.

\paragraph{No data leakage.} The training distribution is disjoint
from any PhysBench, ScienceQA, or other public physics-benchmark
item. The scenes are sampled de-novo from MuJoCo and PhiFlow with
randomized geometry, masses, viscosities, lighting, and camera
poses. No PhysBench image, video, or question text appears in our
training corpus, and the rendering style (single-camera MuJoCo
renderer at $640{\times}480$; SciPy-smoothed PhiFlow density at
$256{\times}256$) is visually distinct from the heterogeneous
in-the-wild PhysBench imagery (App.~\ref{sec:appendix-samples},
Fig.~\ref{fig:physbench_grid}).
Additional training scenes covering the categorical-comparison
families used in SFT R2-redo are shown in
App.~\ref{sec:appendix-samples}, Fig.~\ref{fig:compare_grid}.
Generalization across this train-test domain gap is therefore part
of what we measure.

\begin{figure}[t]
\centering
\setlength{\tabcolsep}{1pt}
\renewcommand{\arraystretch}{0.6}
\begin{tabular}{ccc}
\includegraphics[width=0.30\linewidth,height=1.6cm,keepaspectratio]{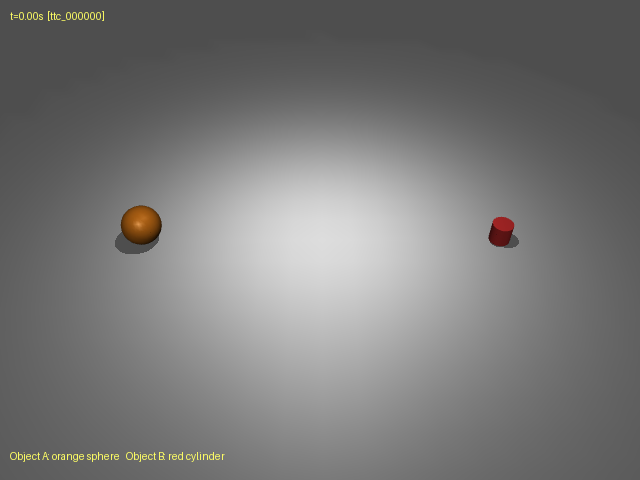} &
\includegraphics[width=0.30\linewidth,height=1.6cm,keepaspectratio]{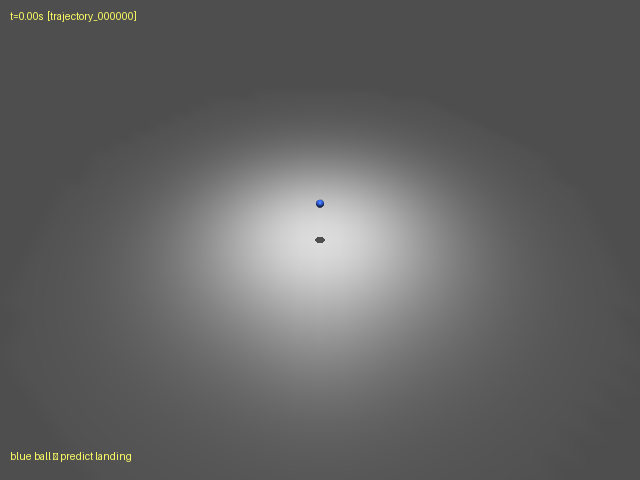} &
\includegraphics[width=0.30\linewidth,height=1.6cm,keepaspectratio]{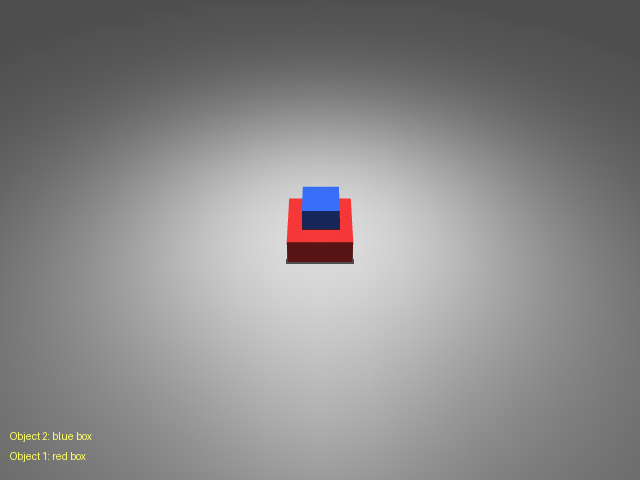} \\
\multicolumn{3}{c}{\footnotesize MuJoCo: TTC / trajectory / stability}\\[3pt]
\includegraphics[width=0.30\linewidth,height=1.6cm,keepaspectratio]{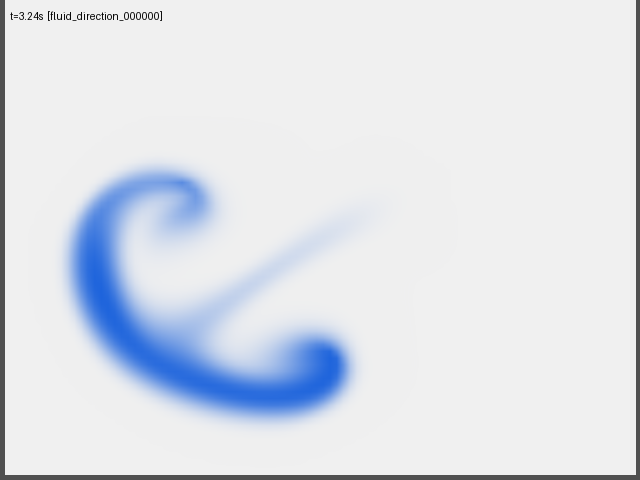} &
\includegraphics[width=0.30\linewidth,height=1.6cm,keepaspectratio]{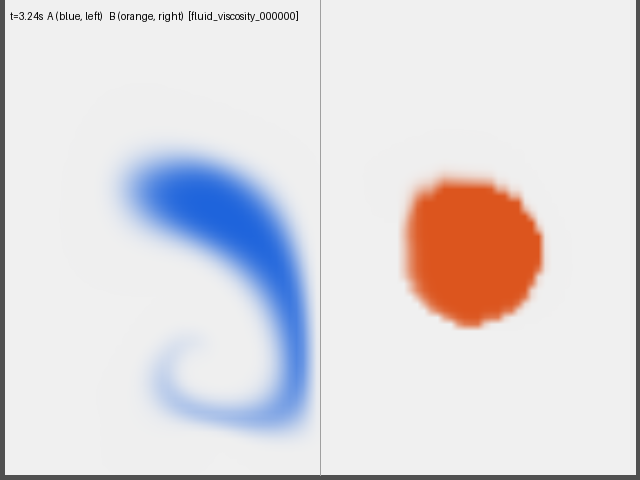} &
\includegraphics[width=0.30\linewidth,height=1.6cm,keepaspectratio]{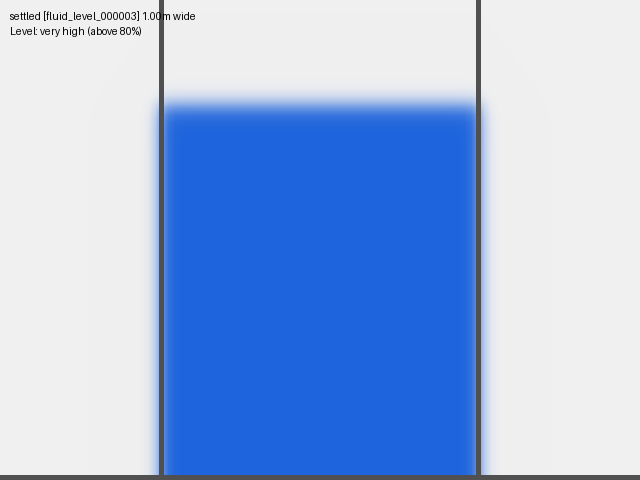} \\
\multicolumn{3}{c}{\footnotesize PhiFlow: direction / viscosity / level}\\
\end{tabular}
\caption{Sample training scenes (one per family). MuJoCo rigid-body
scenes (top) and PhiFlow continuum-fluid scenes (bottom). Full
per-task grids in App.~\ref{sec:appendix-samples}; PhysBench test
scenes in App.~\ref{sec:appendix-samples}, Fig.~\ref{fig:physbench_grid}.}
\label{fig:dataset_overview}
\end{figure}

Figure~\ref{fig:dataset_overview} previews one scene per family;
full per-task grids and PhysBench test scenes are in
Appendix~\ref{sec:appendix-samples}
(Figs.~\ref{fig:mujoco_grid}--\ref{fig:physbench_grid}).

\subsection{Supervised Fine-Tuning}
\label{sec:sft}

We fine-tune Qwen3-VL-30B-A3B-Instruct with LoRA (rank 16, all linear
projections) using teacher-forced answers. All training is performed
on the public Tinker LoRA service~\cite{tinker2025}, which exposes
a managed sampling and gradient endpoint and removes the need for
local GPU infrastructure. We run two SFT rounds in a sequential
curriculum (the second resumes from the first):

\begin{itemize}\itemsep0.05em
  \item \textbf{SFT R1}: 12{,}023 MuJoCo scenes, 1 full epoch
        (751 steps, $\sim 3.7$ wall hours). Covers TTC,
        trajectory, and stability tasks.
  \item \textbf{SFT R2 (low-fidelity fluid, data-fidelity probe)}:
        resumed from R1 on a low-fidelity PhiFlow corpus in which
        $\sim$29\% of fluid scenes lacked the Gaussian density
        smoothing described in \S\ref{sec:data} and carried noisy
        viscosity/direction/level targets. We use this run as an
        intentional data-fidelity probe: if the model is genuinely
        learning physics, training on physically less accurate
        supervision should not improve PhysBench, whereas training on
        physically accurate supervision should. SFT R2 indeed shows
        a partial-eval drop/no-improvement on the Dynamics domain,
        motivating a regeneration of the fluid corpus with corrected
        physics.
  \item \textbf{SFT R2-redo (corrected physics)}: same recipe as SFT
        R2 but on the corrected, Gaussian-smoothed fluid data,
        comprising $2{,}574$ scenes, 644 steps, $\sim 3.9$ wall
        hours, again resuming from R1 weights. With physically
        accurate supervision the model improves on the targeted
        domains (\S\ref{sec:exp}, Tables~\ref{tab:ablation}
        and~\ref{tab:perdomain}),
        completing the data-fidelity contrast and providing evidence
        that the gain tracks the physical quality of the training
        signal.
\end{itemize}

\begin{figure}[t]
\centering
\includegraphics[width=\linewidth]{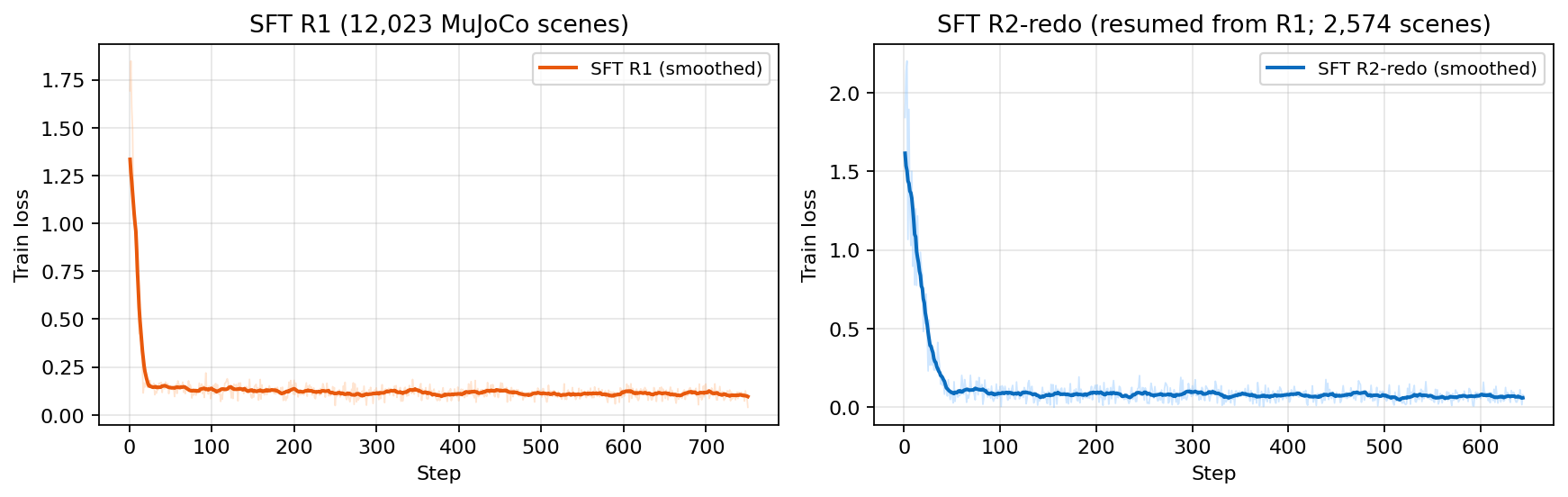}
\caption{SFT training loss for both rounds. \textbf{SFT R1} (orange,
$751$ steps over $12{,}023$ MuJoCo scenes) converges in one epoch.
\textbf{SFT R2-redo} (blue, $644$ steps over $2{,}574$ scenes)
resumes from the R1 weights and is trained on the corrected
PhiFlow continuum data plus the eight categorical comparison tasks.
Loss values are not directly comparable across rounds because the
two corpora differ in token length and label format.}
\label{fig:trainloss}
\end{figure}

\paragraph{Why a single epoch per round.} The SFT R1 training
loss bottoms at $0.076$ near step $400/751$ and drifts up to
$0.136$ by end-of-epoch (Fig.~\ref{fig:trainloss}), already
showing mild overfitting on the \texttt{<answer>} schema; second-
epoch smoke runs confirm rank-16 adapters memorise exact numeric
answers on TTC/trajectory. The same effect reappears at RL: an
exploratory GRPO Run~2 epoch~2 ($475$ extra steps) regressed val
$65.8\%\!\to\!64.3\%$ despite training reward $0.84$ on the small
($n{=}951$) GRPO pool. We therefore keep one epoch per stage.

\subsection{Reinforcement Learning with Verifiable Rewards (GRPO)}
\label{sec:grpo}

SFT only sees the final answer tokens, so it pushes the model
toward the right string but not toward better intermediate
reasoning. We add a third stage using
GRPO~\cite{deepseekmath2024} with simulator-verifiable rewards to
test whether RL can close that gap. GRPO is critic-free, replacing
the value network with a within-prompt baseline. For each prompt we draw $G$
on-policy completions, score each with a scalar reward $r_i$, and
assign every token of completion $i$ the group-normalised advantage
\[
\hat{A}_{i,t} = \frac{r_i - \mathrm{mean}(\{r_j\}_{j=1}^{G})}
                     {\mathrm{std}(\{r_j\}_{j=1}^{G})}
\]
which is then plugged into the PPO~\cite{ppo2017} clipped surrogate
objective with a Kullback--Leibler (KL) penalty to the SFT R2-redo
reference policy.

\paragraph{Reward design.} The reward is a weighted sum of two
simulator-verifiable terms: a \emph{physics correctness} reward
($w_{\text{phys}}{=}0.95$) that scores the parsed answer against
simulator state (exact-match for MCQ, exponential-decay for
continuous targets such as TTC and trajectory), and a small
\emph{format} reward ($w_{\text{fmt}}{=}0.05$) that requires the
\texttt{<reasoning>...</reasoning> <answer>...</answer>} schema. No
human preference labels are used.

\paragraph{Run~2 (low-fidelity fluid, RL data-fidelity probe).} An
initial GRPO run resumed from R2-redo on the same low-fidelity PhiFlow
corpus used in the SFT~R2 probe, providing a parallel data-fidelity
contrast at the RL stage. Consistent with the SFT~R2 observation,
training with physically less accurate supervision yields a $-1.2$pp
movement relative to R1 ($46.3\%$ vs.\ $47.5\%$) and $-1.3$pp relative
to R2-redo ($47.6\%$), with $481$ ($4.9\%$) of completions emitting
non-letter free text that the official extractor scored as empty.
Recovering these via a free-text-to-option matcher (\S\ref{sec:rescue})
restores most of the gap, so the move is largely a format-collapse
artefact. We report it as RL-stage evidence that training-signal
quality matters and as a cautionary note on reward shaping under
formatting pressure.

\paragraph{Run~3 (corrected, GRPO R3).} The reported GRPO model
resumes from R2-redo on a corrected curriculum of $1{,}200$ scenes
that re-balances the corpus: $300$ static-image scenes (preventing
image-only regression) plus $900$ video scenes covering the
directly targeted video task types (TTC, trajectory, stability,
fluid, manipulation, throwing). Categorical prompts keep the same free-text
\texttt{<answer>} schema used in SFT (no MCQ re-wrapping). We use
$G{=}4$, two groups per batch, temperature $0.7$,
max tokens $768$, KL penalty $0.04$, $300$ optimisation steps, and
rank-64 LoRA adapters
(see App.~\ref{sec:appendix-grpo}, Figs.~\ref{fig:grpo_reward}
and~\ref{fig:grpo_coverage} for the full schedule, training-reward
trajectory, and per-task data coverage).

\begin{table}[t]
\caption{Item-level swap from SFT R2-redo to GRPO R3 ($n{=}9{,}786$
PhysBench Test). ``Gained'' = R2-redo wrong, GRPO R3 correct; ``Lost''
= R2-redo correct, GRPO R3 wrong. Rows ordered by $|$net$|$.}
\label{tab:r2_grpo_swap}
\centering
\footnotesize
\setlength{\tabcolsep}{4pt}
\begin{tabular}{llrrr}
\toprule
Mode & Domain & Gained & Lost & Net \\
\midrule
general      & relationships  & 276 & 213 & $+63$ \\
image\&video & property       & 60  & 129 & $-69$ \\
image\&video & dynamics       & 150 & 150 & $0$ \\
image\&video & scene          & 90  & 104 & $-14$ \\
image-only   & property       & 90  & 65  & $+25$ \\
image-only   & dynamics       & 42  & 42  & $0$ \\
\textit{other (4 cells)} &    & 53  & 50  & $+3$ \\
\midrule
\textbf{Total} &              & \textbf{761} & \textbf{753} & $\mathbf{+8}$ \\
\bottomrule
\end{tabular}
\end{table}

\paragraph{What changes after GRPO?} GRPO~R3 does not significantly
improve overall accuracy over SFT~R2-redo ($47.7\%$ vs.\ $47.6\%$,
$+0.08$pp). The matched-item McNemar test confirms this:
$\chi^2=(761-753)^2/(761+753)\approx 0.042$ ($p\approx 0.84$,
$1$\,dof), well within Wilson 95\% CI overlap. At the per-item level,
GRPO~R3 newly rescues $761$ R2-wrong items and newly loses $753$
R2-correct items: a near-even swap (net $+8$ items out of $9{,}786$,
$+0.08\%$). The swap is \emph{not} uniformly distributed
(Table~\ref{tab:r2_grpo_swap}); it concentrates in a few
mode--domain cells.

The pattern: GRPO rescues many \texttt{general:relationships} items
(text-heavy multi-image-option spatial-motion questions R2-redo
confuses), at the price of regressing on \texttt{image\&video:property}
(real-world object-attribute/count questions). For example, GRPO
\emph{rescues} idx~5099 (``If we want the brown pulley to rotate
clockwise, what can we do?''), R2-redo answers ``Increase the
mass of the brown cube'' (\xmark), GRPO produces an explicit
force/torque analysis and answers \textbf{D} (\cmark). It \emph{loses}
idx~4883 (fluid pass-through), R2-redo correct, GRPO becomes more
verbose but commits to a worse spatial inference. Net: GRPO on
$1{,}200$ scenes redistributes where the model commits without
consistently sharpening physics, so we report the per-domain swap in
Table~\ref{tab:r2_grpo_swap} as the main GRPO finding rather than an
accuracy lift.

\paragraph{What GRPO sharpens, and where it saturates.}
Three factors explain why the aggregate move beyond SFT~R2-redo is
small even though the per-domain swap is informative. Coverage was thin:
Run~1's variance-conditioned sampling concentrated rollouts on
$\sim 195/15{,}714$ scenes ($1.2\%$ of the early GRPO scene pool,
which is distinct from the broader SFT candidate pool);
Run~2 fixed the concentration
(Fig.~\ref{fig:grpo_coverage}) but only on $951$ balanced scenes,
and Run~3 trains on $1{,}200$ ($\leq 30$ rollouts per (mode, task)
cell). On top of that, an exploratory Run~2 Epoch~2 ($475$ extra
steps) reached training reward $0.84$ while \emph{regressing} val
from $65.8$ to $64.3\%$, a clear case of overfitting scene-specific
shortcuts on the small fixed pool. And SFT had already absorbed the
bulk of the transferable signal, so GRPO can only sharpen items
where the SFT policy was already indecisive. Practitioners with
fixed compute should likely stop at SFT~R2-redo unless the GRPO
scene pool can be expanded substantially.

\section{Experiments}
\label{sec:exp}

\subsection{Targeted Categories and Mechanism of Impact}
\label{sec:targets}

Our eight training-task families were designed to load on three of
PhysBench's four physics domains. \emph{Direct} targets (training
labels mirror the test subtask) are: TTC, trajectory, fluid
direction/viscosity/level map to \textbf{Dynamics}; stability, mass/size
compare, fluid viscosity/level, counting (cardinality of objects)
map to \textbf{Property} (PhysBench groups counting under
\texttt{property:number}); viewpoint maps to \textbf{Scene}.
\emph{Indirect} targets (shared visual primitives or reasoning style,
no label-level overlap) include stability mapping to Property:attribute
and fluid direction mapping to Relations:motion. The text-only general
mode and the Relationships domain were not directly targeted by
label-level supervision in any family.

Indirectly, fluid-direction training lifts the Relations:motion
subtask even though our fluid labels never use relational language;
the shared cue is a moving body in a frame. ScienceQA-Physics
(\S\ref{sec:transfer}) was not targeted by any family and shows no
significant change: we did not train on textbook physics, and that
physics did not show up in the test.

\subsection{In-Distribution: PhysBench Test ($n{=}9{,}786$)}

Table~\ref{tab:ablation} reports stage-wise accuracy on the full
PhysBench Test set; Table~\ref{tab:perdomain} breaks the same
evaluations down by physics domain.

\begin{table}[t]
\caption{PhysBench Test accuracy across pipeline stages
($n{=}9{,}786$, $T{=}0$, max\_tokens 512). $\Delta$ is vs.\ Baseline.
Inter-trained-checkpoint gaps (R1 vs.\ R2-redo vs.\ GRPO R3) lie
within overlapping Wilson 95\% CIs and should not be read as
significant; only gaps to Baseline are. GRPO Run~2 is the
data-fidelity probe trained on the low-fidelity fluid corpus
(\S\ref{sec:grpo}). \textbf{Bold} marks the best entry per column.}
\label{tab:ablation}
\centering
\footnotesize
\setlength{\tabcolsep}{4pt}
\begin{tabular}{lccccc}
\toprule
Stage & Overall & img-only & img\&vid & general & $\Delta$ \\
\midrule
Baseline      & 40.7 & 58.4 & 38.8 & 27.5 & n/a \\
SFT R1        & 47.5 & 58.5 & 50.2 & 27.2 & $+6.8$ \\
SFT R2-redo   & 47.6 & 58.7 & \textbf{51.5} & 23.8 & $+6.9$ \\
GRPO Run~2    & 46.3 & 56.3 & 49.2 & 26.1 & $+5.6$ \\
GRPO R3       & \textbf{47.7} & \textbf{59.5} & 50.1 & \textbf{27.6} & \textbf{$+7.0$} \\
\bottomrule
\end{tabular}
\end{table}

\begin{table}[t]
\caption{Per-task-type accuracy on PhysBench Test. \textbf{Bold}
marks the best entry per column.}
\label{tab:perdomain}
\centering
\small
\begin{tabular}{lcccc}
\toprule
Stage & Dynamics & Property & Relations & Scene \\
\midrule
Baseline       & 37.3 & 56.6 & 41.9 & 26.0 \\
SFT R1         & 44.4 & 56.9 & 43.2 & 44.8 \\
SFT R2-redo    & 43.9 & \textbf{57.9} & 42.0 & \textbf{46.1} \\
GRPO Run~2     & \textbf{45.3} & 55.6 & 41.3 & 41.6 \\
\textbf{GRPO R3 (ours)} & 44.3 & 56.1 & \textbf{44.7} & 45.5 \\
\bottomrule
\end{tabular}
\end{table}

The largest test-set lifts in Table~\ref{tab:perdomain} fall on the
domains the mapping in \S\ref{sec:targets} predicts: \textbf{Scene}
$+20.1$pp (from $26.0$ to $46.1\%$ at SFT R2-redo, driven by
viewpoint and format alignment),
\textbf{Dynamics} $+6.6$pp ($37.3$ to $43.9\%$ at R2-redo, driven by
TTC, trajectory, and fluid tasks; SFT~R1 alone reaches
$44.4\%$/${+}7.1$pp, and the small R1-to-R2-redo regression on
Dynamics is itself within Wilson CI noise), and \textbf{Property}
$+1.3$pp (stability, mass/size). At the mode level: image\&video gains
$+12.7$pp at R2-redo (the modality our video rollouts match),
image-only is flat ($+0.3$pp at R2-redo, no static-image training),
and the un-targeted general mode regresses $-3.7$pp under SFT.

Synthetic SFT alone delivers the bulk of the gain ($+6.9$pp
overall and $+20.1$pp on Scene at SFT~R2-redo), with the largest
moves on image\&video ($+12.7$pp). The text-only ``general'' mode
regresses $-3.7$pp under SFT and is then recovered by GRPO~R3
(restored to $27.6\%$). GRPO~R3 additionally adds $+2.7$pp on
Relationships ($42.0\!\to\!44.7\%$), a non-targeted domain, at the
cost of small movements on Property and Scene; the per-stage swap
is in Table~\ref{tab:r2_grpo_swap}.

\subsection{Per-Domain Specialisation}

\begin{figure*}[!t]
\centering
\includegraphics[width=0.92\linewidth]{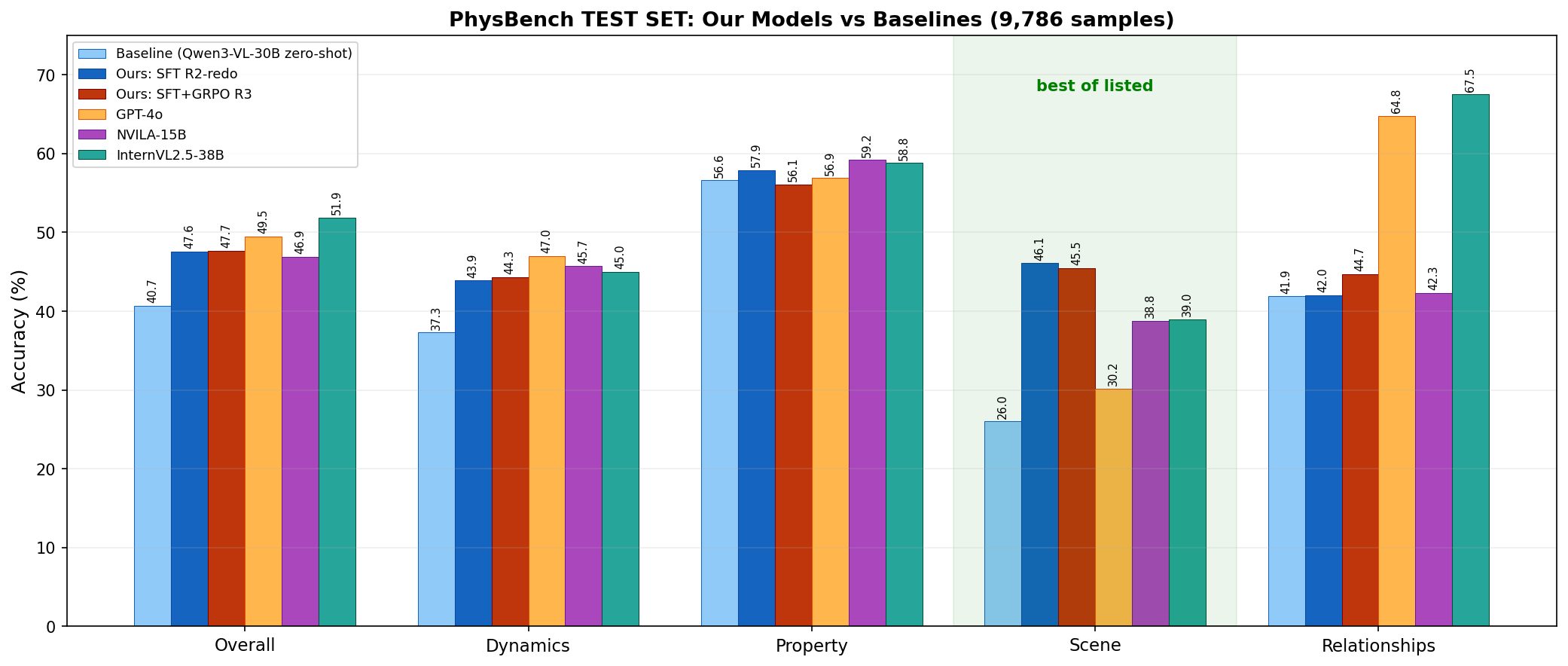}
\caption{PhysBench Test accuracy
($n{=}9{,}786$) for the un-tuned Qwen3-VL-30B baseline, our
PhysSim-VLM checkpoints (SFT R1, SFT R2-redo, GRPO R3), and three
public reference VLMs from the PhysBench leaderboard
(GPT-4o~\cite{gpt4o2024}, NVILA-15B~\cite{nvila2024},
InternVL2.5-38B~\cite{internvl2_5}). Our synthetic-only training
recipe lifts overall accuracy by ${+}6.9$pp at SFT R2-redo
(${+}7.0$pp at GRPO R3) and Scene by ${+}20.1$pp. Reference rows
are reproduced from the public PhysBench leaderboard and the
``best of listed'' annotation in the Scene column refers to the
four reference rows shown; for transparency we note that each
contributor's prompting and extraction conventions can affect
cross-row comparability.}
\label{fig:pbcompare}
\end{figure*}

Figure~\ref{fig:pbcompare} and Table~\ref{tab:leaderboard} situate
our SFT R1, SFT R2-redo, and GRPO R3 checkpoints against the
un-tuned Qwen3-VL-30B baseline and several public PhysBench
leaderboard entries, broken down by physics domain.

\begin{table}[t]
\caption{Position on the public PhysBench leaderboard (29-model
snapshot, 2026-04-01)~\cite{physbench2024}, per physics domain.
Reference rows (GPT-4o~\cite{gpt4o2024}, InternVL2.5-78B/38B,
InternVL2-76B~\cite{internvl2_5}, NVILA-15B~\cite{nvila2024}) are
reproduced from the public PhysBench leaderboard under each
contributor's evaluation conventions; see Fig.~\ref{fig:pbcompare}
for the comparability note.}
\label{tab:leaderboard}
\centering
\footnotesize
\setlength{\tabcolsep}{4pt}
\begin{tabular}{lcccc}
\toprule
Model & Prop. & Rel. & Scene & Dyn. \\
\midrule
GPT-4o                  & 56.91 & 64.80 & 30.15 & \textbf{46.99} \\
InternVL2.5-78B         & \textbf{60.32} & 62.13 & 37.32 & 46.11 \\
InternVL2.5-38B         & 58.77 & \textbf{67.51} & 39.04 & 45.00 \\
NVILA-15B               & 59.16 & 42.34 & 38.78 & 45.72 \\
InternVL2-76B           & 57.65 & 52.43 & 38.07 & 40.12 \\
\midrule
Qwen3-VL-30B (base)     & 56.60 & 41.90 & 26.00 & 37.30 \\
\textbf{Ours (R1)}      & 56.90 & 43.20 & 44.80 & 44.40 \\
\textbf{Ours (R2-redo)} & 57.90 & 42.00 & 46.10 & 43.90 \\
\textbf{Ours (GRPO R3)} & 56.10 & 44.70 & 45.50 & 44.30 \\
\bottomrule
\end{tabular}
\end{table}

Reference rows are reproduced from the public PhysBench leaderboard
under each contributor's evaluation conventions. Two patterns are
consistent: on Scene (the dimension our MuJoCo data targets most
directly) our trained checkpoints score $44.8$--$46.1$, in the same
range as the reference rows; on Relationships, where our training
data carries no relational annotation, gains are smaller and mainly
emerge after GRPO, while the largest gains concentrate on the
directly targeted Property/Dynamics/Scene domains.

\begin{figure}[t]
\centering
\includegraphics[width=\linewidth]{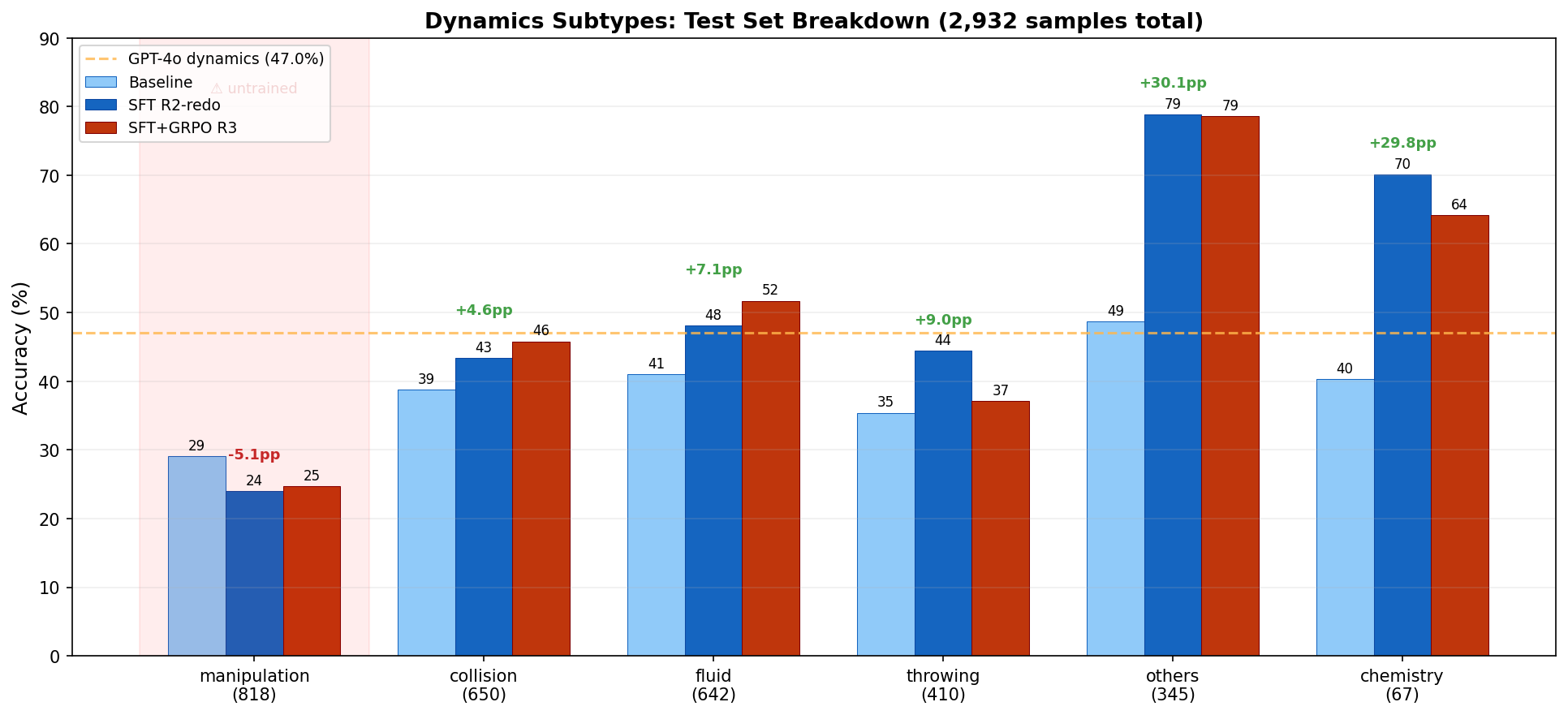}
\caption{Per-subtask accuracy on PhysBench \textbf{Dynamics}
subtypes ($n{=}2{,}932$). Bars: baseline (light blue), SFT R2-redo
(blue), SFT$+$GRPO R3 (red); dashed line: GPT-4o Dynamics ($47.0\%$;
Table~\ref{tab:leaderboard} reports $46.99\%$).
Targeted families (\texttt{collision}, \texttt{fluid}, \texttt{throwing})
gain $+4.6$ to $+9.0$pp; the un-trained \texttt{others} and
\texttt{chemistry} buckets show large rises ($+30.1$pp, $+29.8$pp)
that look like latent-skill recovery (\S\ref{sec:rescue}). The
small \texttt{manipulation} regression ($-5.1$pp, untrained subtype)
is consistent with curriculum coverage.}
\label{fig:dynimp}
\end{figure}

\paragraph{Why the Scene domain moves so much.} The baseline scores
$26.0\%$ on Scene, near the $25\%$ random-guess floor, while the
extractor still finds a letter in $96.6\%$ of baseline responses
(\S\ref{sec:rescue}); the per-subtask shifts are visualised in
Fig.~\ref{fig:dynimp}. Two SFT effects drive the Scene jump. The
model stops hedging across options and commits to one, dropping
unparseable ``other-wrong'' responses from $23\%$ to $7\%$. On top
of that, multi-camera viewpoint training (camera pose as label)
directly lifts Scene\texttt{:viewpoint} by $+23.6$pp ($n{=}1008$).
Two large non-targeted subtask gains, Scene\texttt{:air}
($+33.3$pp, $n{=}42$) and Scene\texttt{:temperature} ($+41.4$pp,
$n{=}58$), look like the same decisiveness effect surfacing latent
baseline ability that the extractor previously did not surface; we
did not train on air or temperature. The Scene-domain lift is
therefore part true new skill (viewpoint), part recovery of latent
baseline knowledge.

\subsection{Capability Preservation: ScienceQA-Physics}
\label{sec:transfer}

Since we trained on visual-physics simulator scenes only, we use
ScienceQA-Physics as a \emph{capability-preservation probe}, not a
transfer claim: did SFT narrow the model into a visual-physics
specialist that forgets its prior K-12 textbook ability? On the
vision-essential subset ($n{=}425$, $\geq 1$ image), SFT R2-redo
scores $79.53\%$ ($338/425$, Wilson 95\% CI~\cite{wilson1927}
$[75.44, 83.09]$) vs.\ baseline $84.00\%$ ($357/425$,
$[80.21, 87.18]$); a two-proportion $z$-test gives $z{=}-1.69$
($p{=}0.09$), so the directional $-4.5$pp gap is \emph{not}
statistically significant and the two CIs overlap. We read this
cautiously: SFT \textbf{does not significantly degrade} prior
textbook-physics ability at this sample size, but the probe is
underpowered ($\sim 50\%$ power for a true $-4.5$pp effect), so
the result is consistent with both no harm and a small drop.
A larger off-distribution evaluation and a broader visual question
answering (VQA) preservation
check (beyond physics-only ScienceQA) are needed to upgrade this
to a positive generalist-VLM claim; we note this in
\S\ref{sec:limitations}.

\section{Analysis}
\label{sec:analysis}

\subsection{Failure-Mode Taxonomy}

\begin{table}[t]
\caption{Failure-mode taxonomy on PhysBench Test ($n{=}9{,}786$ per
column). Numbers are absolute counts; percentages of the column total
in parentheses. Buckets are assigned in priority order
(off-by-1 MCQ first, then terse-wrong-letter on remaining items, then
verbose categories), so each item appears in exactly one row but the
\emph{shape categories} are not mutually exclusive in the underlying
behaviour (e.g.\ a terse single letter that is off-by-one is counted
as off-by-1 MCQ, not terse-wrong-letter).}
\label{tab:failures}
\centering
\scriptsize
\setlength{\tabcolsep}{3pt}
\begin{tabular}{lcccc}
\toprule
Mode & Base. & R1 & R2-redo & GRPO R3 \\
\midrule
correct              & 3984 (40.7) & 4649 (47.5) & 4662 (47.6) & \textbf{4670 (47.7)} \\
off-by-1 MCQ         & 2685 (27.4) & 2244 (22.9) & 2315 (23.7) & 2268 (23.2) \\
other wrong          & 2256 (23.1) & 891 (9.1)   & 725 (7.4)   & 924 (9.4)   \\
wrong w/ physics     & 611 (6.2)   & 101 (1.0)   & 57 (0.6)    & 183 (1.9)   \\
terse wrong letter   & 149 (1.5)   & 1014 (10.4) & 1048 (10.7) & 974 (10.0)  \\
terse wrong          & 1 (0.0)     & 873 (8.9)   & 979 (10.0)  & 766 (7.8)   \\
empty response       & 89 (0.9)    & 0 (0.0)     & 0 (0.0)     & 0 (0.0)     \\
unparseable          & 11 (0.1)    & 14 (0.1)    & 0 (0.0)     & 1 (0.0)     \\
refusal              & 0           & 0           & 0           & 0           \\
\bottomrule
\end{tabular}
\end{table}

Table~\ref{tab:failures} buckets every one of the $9{,}786$
predictions per checkpoint into exactly one of nine response-shape
categories. The dominant failure mode at every stage is
\emph{off-by-one MCQ},
a parseable single-letter response in $\{$A,B,C,D$\}$ that
disagrees with the gold letter by exactly one position in option
order ($23$ to $27\%$ of all responses, $43$ to $46\%$ of all
failures); the gap is one of discrimination between adjacent
options, not absent physics knowledge. SFT sharply collapses the
``verbose-but-wrong-with-physics'' mode ($6.2\%$ to $0.6\%$): the
model stops producing long, fluent, wrong explanations. It also
introduces a new failure mode, terse wrong answers ($1.5\%$ to
$10.7\%$), as the model adopts the short teacher-forced answer
style.

\subsection{Chain-of-Thought Length and Physics Vocabulary}
\label{sec:cot}

Chain-of-thought prompting~\cite{cot2022} is the standard lever for
eliciting step-by-step reasoning from instruction-tuned LLMs. We
analyse the post-SFT response length and lexical content as a proxy
for whether SFT changes the \emph{shape} of model reasoning, not just
the final letter.

\begin{table}[t]
\caption{Response-length and physics-vocabulary statistics on
PhysBench Test. Density = curated physics-vocabulary token fraction
$\times 100$.}
\label{tab:cot}
\centering
\small
\begin{tabular}{lccc}
\toprule
Checkpoint & Mean len. & Physics dens. & $\Delta_{c-w}$ \\
\midrule
Baseline    & 129 & 1.36 & $-0.20$ \\
SFT R1      & 13  & 2.57 & $-0.39$ \\
SFT R2-redo & 5   & 2.80 & $-0.38$ \\
GRPO R3     & 18  & 2.87 & $-0.45$ \\
\bottomrule
\end{tabular}
\end{table}

Response length and physics-vocabulary density move in opposite
directions (Table~\ref{tab:cot}). Mean response length collapses
from $129$ to $5$ words at SFT R2-redo, recovering to $18$ after
GRPO R3: the model adopts the curt teacher-forced style, so
whatever physics it uses sits in the weights, not in visible
chain-of-thought. Per-token physics-vocabulary density meanwhile
rises monotonically from $1.36\%$ to $2.87\%$ at GRPO R3. On
\emph{wrong} answers, density is slightly higher than on correct
ones ($\Delta_{c-w}<0$), so fluent physics language is not a
positive indicator of correctness here; this is a hallucination
pattern apparently inherited from the teacher labels.

\subsection{Calibration Without Logprobs}

\begin{table}[t]
\caption{Calibration proxies on PhysBench Test (full $n{=}9{,}786$).
Letter-bias = $\mathrm{KL}(\text{pred}~\|~\text{GT})$; calibration gap =
$P(\text{hedge}\,|\,\text{wrong}) - P(\text{hedge}\,|\,\text{correct})$.}
\label{tab:calib}
\centering
\small
\begin{tabular}{lccc}
\toprule
Model & Letter A\% & Letter-bias & Calib.\ gap \\
\midrule
Baseline      & 37.2 & 0.0626 & $+6.79$ \\
SFT R1        & 25.7 & 0.0034 & $+0.51$ \\
SFT R2-redo   & 29.0 & 0.0139 & $-0.24$ \\
GRPO R3       & 21.1 & 0.0432 & $+0.28$ \\
\bottomrule
\end{tabular}
\end{table}

\begin{table}[t]
\caption{Subtask-improvement breadth across all $39$ PhysBench
subtasks: a generalisation-vs-overfit proxy.}
\label{tab:breadth}
\centering
\footnotesize
\setlength{\tabcolsep}{4pt}
\begin{tabular}{lcccc}
\toprule
Checkpoint & Improved & Regressed & Mean $\Delta$ & Median $\Delta$ \\
\midrule
SFT R1      & 25 & 7 & $+10.97$ & $+6.90$ \\
SFT R2-redo & 27 & 5 & $+11.58$ & $+6.15$ \\
GRPO R3     & 26 & 5 & $+8.64$  & $+6.95$ \\
\bottomrule
\end{tabular}
\end{table}

Because the Tinker sampling API does not expose token logprobs, we
use the response-text proxies in Tables~\ref{tab:calib}
and~\ref{tab:breadth}. The baseline has a strong letter-prior bias
toward ``A'' ($37.2\%$ vs.\ ground-truth $25.6\%$); SFT flattens
this prior and GRPO R3 over-corrects toward ``D''. The
hedging-language gap collapses (${+}6.79$ to ${-}0.24$pp at SFT
R2-redo, ${+}0.28$pp at GRPO R3): the model becomes more decisive
but slightly over-confident on wrong answers, a known SFT side
effect that GRPO partially repairs. The breadth check
(Table~\ref{tab:breadth}) shows SFT R2-redo improving $27$ of $39$
PhysBench subtasks and regressing only $5$, so the gain is spread
out, not driven by a few subtasks.

\subsection{Format vs.\ physics, and parser sensitivity}
\label{sec:rescue}

A natural worry is that the $+6.9$pp lift reflects the model
learning the A/B/C/D convention, not physics.
MCQ format learning is ruled out by construction:
the training corpus contains \emph{no multiple-choice questions
and no A/B/C/D labels}; every answer is a free-text simulator-state
string (e.g.\ ``the red sphere arrives first'') inside
\texttt{<answer>} tags, so the model never observes an option
letter during training.
The baseline already scores $40.7\%$ precisely because the
last-letter extractor already finds a letter in $96.6\%$ of
its verbose responses---format extraction was fully functional
before SFT.
A residual concern remains: SFT may teach a ``commit to one
answer'' prior that makes extraction \emph{more reliable}
without improving physics competence. A strict extractor
(leading option letter or ``Answer: X'') moves SFT scores
up by only $0.7$--$1.2$pp while dropping the verbose baseline
by $-19.8$pp, confirming the SFT gain is largely
extractor-insensitive; full numbers are in
Appendix~\ref{sec:appendix-rescue}. The intended shuffled-physics
control exceeded our budget; we leave it open. Overall, SFT R1
contributes most parser-sensitive rescues, R2-redo adds narrower
corrections, and GRPO R3 mainly redistributes errors.

\section{Limitations}
\label{sec:limitations}

This study focuses on transfer from synthetic scenes to PhysBench
and uses ScienceQA-Physics ($n{=}425$) only as a capability-preservation
probe, which is underpowered to detect small effects; a positive
generalist-VLM claim requires a broader, non-physics VQA evaluation
that we leave to future work. We also do not run the clean causal
control (SFT on the same schema with shuffled-physics labels) that
would fully separate format-commitment from new physics capability;
this control exceeded our compute budget and is the most important
missing experiment. The training curriculum targets selected physics
families (with rigid-body MuJoCo scenes outnumbering filtered
PhiFlow continuum scenes roughly $4{:}1$), so improvements are
strongest in domains with direct or indirect coverage. We evaluate
one base VLM and one main GRPO configuration, leaving broader
architectural and RL hyperparameter sweeps for future work, and
LoRA-rank and reward-weight sweeps were not exhaustive (we used
rank $16$ at SFT and rank $64$ at GRPO based on early stability
runs). Cost is reported in Tinker hosted-API credits; the $\$4$--$\$5$
per SFT epoch corresponds to roughly $4$--$5$ Tinker wall-clock hours
per epoch, and all stages combined total under $12$ wall-clock hours.

\section{Conclusion and Future Work}
\label{sec:conclusion}

Synthetic scenes generated with physically consistent supervision
improve real-world visual physics reasoning in VLMs at low
cost. Synthetic-only SFT delivers a $+6.9$pp PhysBench lift with
broad subtask coverage and a $+20.1$pp gain on Scene, and a
follow-up GRPO stage preserves this aggregate gain ($+7.0$pp over
baseline) while adding targeted improvements on text-heavy
\texttt{general:relationships} questions the SFT model misses. A
data-fidelity probe at both stages further shows that the gains
track the physical quality of the synthetic signal: physically
accurate fluid supervision improves PhysBench, while a deliberately
low-fidelity variant of the same corpus does not. Together, these
results support synthetic physics as a practical, reproducible
supervision signal for grounded visual reasoning without manual
labeling.

Future work has four directions. First, expand the synthetic
curriculum beyond rigid-body and continuum-fluid scenes to
relational and temporal families (e.g.\ multi-object causal chains,
deformables, soft contact) that directly target the PhysBench
Relationships domain currently weakest in our coverage. Second,
run the deferred shuffled-physics SFT control and explore
process-level verifiable rewards (per-frame state, intermediate
predicates) so RL improves aggregate accuracy rather than only
redistributing errors. Third, broaden off-distribution evaluation
beyond the underpowered ScienceQA-Physics probe to larger physics
suites (e.g.\ SeePhys, PhysReason), to free-form, non-MCQ physics
QA, and to a broader generalist VQA probe to upgrade
capability-preservation into a positive generalist-VLM claim.
Fourth, run the same recipe on additional base VLMs and a
lightweight sim-to-real mix to map when synthetic-only supervision
saturates.

\paragraph{Reproducibility.} The synthetic training data are
publicly available on the Hugging Face Hub: the full corpus at
\url{https://huggingface.co/datasets/Swastikr/PhysSim-VLM-Dataset}
and the corrected SFT~R2 split at
\url{https://huggingface.co/datasets/Swastikr/PhysSim-VLM-SFT-R2-Data}.
We additionally release the synthetic data generation scripts
(MuJoCo and PhiFlow), the eight task-family prompt templates, the
LoRA adapter configurations for SFT R1, SFT R2-redo and GRPO R3, the
PhysBench / ScienceQA-Physics evaluation harness, the standard and
strict output extractors used in \S\ref{sec:rescue}, and per-item
predictions for every reported checkpoint in the project code
repository,\footnote{Code repository:
\url{https://github.com/QuantumByte-01/PhysSim-VLM} (released with the
camera-ready).} so that paired tests (e.g.\ McNemar, paired
bootstrap) and parser-sensitivity reproductions can be re-run
independently. Total training cost was under \$30 in hosted-API
credits, plus approximately \$12 per full PhysBench Test evaluation
sweep; underlying hardware is managed by the Tinker service and is
not user-visible.

\section*{Acknowledgments}
We thank the Thinking Machines team for access to the Tinker
managed LoRA fine-tuning service, which enabled all training and
evaluation on hosted infrastructure without local GPUs. We also
thank the Indian Institute of Information Technology Raichur for
institutional support, and the AI4Physics @ ICML 2026 reviewers
for thorough and constructive feedback that shaped the
camera-ready version.

\section*{Impact Statement}
This paper presents work whose goal is to advance the field of
machine learning, specifically the physical reasoning capabilities
of vision-language models. The core contribution is a low-cost,
fully synthetic training pipeline that requires no human-annotated
data and no local GPU, making physics-grounded VLM research more
accessible to resource-constrained research groups. The training
data and generation code are publicly released to support
reproducibility and follow-on research.

We do not foresee immediate negative societal consequences specific
to this work. The fine-tuned model is not deployed in any
safety-critical system, and the improvements demonstrated are
confined to a constrained physics-reasoning benchmark. Potential
downstream misuse of improved physical reasoning in VLMs (e.g.\
in autonomous systems) is a concern for the broader field and is
mitigated by the modest scale of the gains reported here. We
release all artifacts under permissive open licenses to encourage
transparent research use.

\bibliography{example_paper}

@inproceedings{physbench2024,
  title={{PhysBench}: Benchmarking and Enhancing Vision-Language Models for Physical World Understanding},
  author={Chow, Wei and Mao, Jiageng and Li, Boyi and Seita, Daniel and Guizilini, Vitor and Wang, Yue},
  booktitle={International Conference on Learning Representations (ICLR)},
  year={2025},
  eprint={2501.16411},
  archivePrefix={arXiv},
}

@article{deepseekr12025,
  title={{DeepSeek-R1}: Incentivizing Reasoning Capability in {LLMs} via Reinforcement Learning},
  author={DeepSeek-AI},
  journal={arXiv preprint arXiv:2501.12948},
  year={2025},
}

@article{qwen3vl2025,
  title={{Qwen3-VL} Technical Report},
  author={Qwen Team},
  journal={arXiv preprint arXiv:2511.21631},
  year={2025},
}

@inproceedings{scienceqa2022,
  title={Learn to Explain: Multimodal Reasoning via Thought Chains for Science Question Answering},
  author={Lu, Pan and Mishra, Swaroop and Xia, Tony and Qiu, Liang and Chang, Kai-Wei and Zhu, Song-Chun and Tafjord, Oyvind and Clark, Peter and Kalyan, Ashwin},
  booktitle={Advances in Neural Information Processing Systems (NeurIPS)},
  year={2022},
}

@inproceedings{contphy2024,
  title={{ContPhy}: Continuum Physical Concept Learning and Reasoning from Videos},
  author={Zheng, Zhicheng and Yan, Xin and Chen, Zhenfang and Wang, Jingzhou and Lim, Qin Zhi Eddie and Tenenbaum, Joshua B and Gan, Chuang},
  booktitle={International Conference on Machine Learning (ICML)},
  year={2024},
}

@inproceedings{clevrer,
  title={{CLEVRER}: {C}ollision Events for Video Representation and Reasoning},
  author={Yi, Kexin and Gan, Chuang and Li, Yunzhu and Kohli, Pushmeet and Wu, Jiajun and Torralba, Antonio and Tenenbaum, Joshua B.},
  booktitle={International Conference on Learning Representations (ICLR)},
  year={2020},
}

@inproceedings{physgen2024,
  title={{PhysGen}: Rigid-Body Physics-Grounded Image-to-Video Generation},
  author={Liu, Shaowei and Ren, Zhongzheng and Gupta, Saurabh and Wang, Shenlong},
  booktitle={European Conference on Computer Vision (ECCV)},
  year={2024},
  eprint={2409.18964},
  archivePrefix={arXiv},
}

@inproceedings{rloo2024,
  title={Back to Basics: Revisiting {REINFORCE} Style Optimization for Learning from Human Feedback in {LLMs}},
  author={Ahmadian, Arash and Cremer, Chris and Gall{\'e}, Matthias and Fadaee, Marzieh and Kreutzer, Julia and Pietquin, Olivier and {\"U}st{\"u}n, Ahmet and Hooker, Sara},
  booktitle={Annual Meeting of the Association for Computational Linguistics (ACL)},
  year={2024},
}

@inproceedings{mujoco2012,
  title={{MuJoCo}: A Physics Engine for Model-Based Control},
  author={Todorov, Emanuel and Erez, Tom and Tassa, Yuval},
  booktitle={IEEE/RSJ International Conference on Intelligent Robots and Systems (IROS)},
  pages={5026--5033},
  year={2012},
}

@inproceedings{phiflow2020,
  title={Learning to Control {PDE}s with Differentiable Physics},
  author={Holl, Philipp and Koltun, Vladlen and Thuerey, Nils},
  booktitle={International Conference on Learning Representations (ICLR)},
  year={2020},
  eprint={2001.07457},
  archivePrefix={arXiv},
}

@inproceedings{lora2022,
  title={{LoRA}: Low-Rank Adaptation of Large Language Models},
  author={Hu, Edward J and Shen, Yelong and Wallis, Phillip and Allen-Zhu, Zeyuan and Li, Yuanzhi and Wang, Shean and Wang, Lu and Chen, Weizhu},
  booktitle={International Conference on Learning Representations (ICLR)},
  year={2022},
}

@article{nvila2024,
  title={{NVILA}: Efficient Frontier Visual Language Models},
  author={Liu, Zhijian and Zhu, Ligeng and Shi, Baifeng and others},
  journal={arXiv preprint arXiv:2412.04468},
  year={2024},
}

@article{wilson1927,
  title={Probable Inference, the Law of Succession, and Statistical Inference},
  author={Wilson, Edwin B.},
  journal={Journal of the American Statistical Association},
  volume={22},
  number={158},
  pages={209--212},
  year={1927},
}

@article{ppo2017,
  title={Proximal Policy Optimization Algorithms},
  author={Schulman, John and Wolski, Filip and Dhariwal, Prafulla and Radford, Alec and Klimov, Oleg},
  journal={arXiv preprint arXiv:1707.06347},
  year={2017},
}

@article{deepseekmath2024,
  title={{DeepSeekMath}: Pushing the Limits of Mathematical Reasoning in Open Language Models},
  author={Shao, Zhihong and Wang, Peiyi and Zhu, Qihao and Xu, Runxin and Song, Junxiao and Bi, Xiao and Zhang, Haowei and Zhang, Mingchuan and Li, Y. K. and Wu, Y. and Guo, Daya},
  journal={arXiv preprint arXiv:2402.03300},
  year={2024},
}

@inproceedings{cot2022,
  title={Chain-of-Thought Prompting Elicits Reasoning in Large Language Models},
  author={Wei, Jason and Wang, Xuezhi and Schuurmans, Dale and Bosma, Maarten and Ichter, Brian and Xia, Fei and Chi, Ed H. and Le, Quoc V. and Zhou, Denny},
  booktitle={Advances in Neural Information Processing Systems (NeurIPS)},
  year={2022},
}

@misc{gpt4o2024,
  title={{GPT-4o} System Card},
  author={{OpenAI}},
  year={2024},
  eprint={2410.21276},
  archivePrefix={arXiv},
}

@article{internvl2_5,
  title={Expanding Performance Boundaries of Open-Source Multimodal Models with Model, Data, and Test-Time Scaling},
  author={Chen, Zhe and Wang, Weiyun and Cao, Yue and Liu, Yangzhou and Gao, Zhangwei and Cui, Erfei and Zhu, Jinguo and Ye, Shenglong and Tian, Hao and Liu, Zhaoyang and others},
  journal={arXiv preprint arXiv:2412.05271},
  year={2024},
}

@misc{seephys2025,
  title={{SeePhys}: Does Seeing Help Thinking? Benchmarking Vision-Based Physics Reasoning},
  author={Xiang, Kun and Li, Heng and Zhang, Terry Jingchen and Huang, Yinya and others},
  year={2025},
  eprint={2505.19099},
  archivePrefix={arXiv},
}

@misc{syntheticvision2024,
  title={{Physics Context Builders}: A Modular Framework for Physical Reasoning in Vision-Language Models},
  author={Balazadeh, Vahid and Ataei, Mohammadmehdi and Cheong, Hyunmin and Khasahmadi, Amir Hosein and Krishnan, Rahul G.},
  year={2024},
  eprint={2412.08619},
  archivePrefix={arXiv},
}

@inproceedings{labelfreephysics2017,
  title={Label-Free Supervision of Neural Networks with Physics and Domain Knowledge},
  author={Stewart, Russell and Ermon, Stefano},
  booktitle={AAAI Conference on Artificial Intelligence},
  year={2017},
}

@misc{physreason2025,
  title={{PhysReason}: A Comprehensive Benchmark Towards Physics-Based Reasoning},
  author={Zhang, Xinyu and Dong, Yuxuan and Wu, Yanrui and others},
  year={2025},
  eprint={2502.12054},
  archivePrefix={arXiv},
}

@misc{tinker2025,
  title={Tinker: A Managed {LoRA} Fine-Tuning Service for Large Language and Vision Models},
  author={{Thinking Machines}},
  year={2025},
  howpublished={Public managed fine-tuning API.},
  note={Accessed 2026-04.},
}

@misc{intphys2018,
  title={{IntPhys}: A Framework and Benchmark for Visual Intuitive Physics Reasoning},
  author={Riochet, Ronan and Castro, Mario Ynocente and Bernard, Mathieu and Lerer, Adam and Fergus, Rob and Izard, V{\'e}ronique and Dupoux, Emmanuel},
  year={2018},
  eprint={1803.07616},
  archivePrefix={arXiv},
}

@inproceedings{physion2021,
  title={{Physion}: Evaluating Physical Prediction from Vision in Humans and Machines},
  author={Bear, Daniel M. and Wang, Elias and Mrowca, Damian and Binder, Felix J. and Tung, Hsiao-Yu Fish and Pramod, R T and Holdaway, Cameron and Tao, Sirui and Smith, Kevin and Sun, Fan-Yun and Fei-Fei, Li and Kanwisher, Nancy and Tenenbaum, Joshua B. and Yamins, Daniel L. K. and Fan, Judith E.},
  booktitle={Advances in Neural Information Processing Systems (NeurIPS) Datasets and Benchmarks Track},
  year={2021},
}

@misc{videophy2024,
  title={{VideoPhy}: Evaluating Physical Commonsense for Video Generation},
  author={Bansal, Hritik and Lin, Zongyu and Xie, Tianyi and Zong, Zeshun and Yarom, Michal and Bitton, Yonatan and Jiang, Chenfanfu and Sun, Yizhou and Chang, Kai-Wei and Grover, Aditya},
  year={2024},
  eprint={2406.03520},
  archivePrefix={arXiv},
}

@misc{gao2024physvlm,
  title={Physically Grounded Vision-Language Models for Robotic Manipulation},
  author={Gao, Jensen and Sarkar, Bidipta and Xia, Fei and Xiao, Ted and Wu, Jiajun and Ichter, Brian and Majumdar, Anirudha and Sadigh, Dorsa},
  year={2024},
  eprint={2309.02561},
  archivePrefix={arXiv},
}

@misc{phyworld2024,
  title={How Far is Video Generation from World Model: A Physical Law Perspective},
  author={Kang, Bingyi and Yue, Yang and Lu, Rui and Lin, Zhijie and Zhao, Yang and Wang, Kaixin and Huang, Gao and Feng, Jiashi},
  year={2024},
  eprint={2411.02385},
  archivePrefix={arXiv},
}
\bibliographystyle{icml2026}

\appendix
\section{Appendix}

\subsection{Training-Task Families and PhysBench Mapping}
\label{sec:appendix-mapping}

Table~\ref{tab:family-map} lists the eight synthetic training-task
families and the PhysBench domains they are designed to load on,
expanding the mechanism summary in \S\ref{sec:targets}. \emph{Direct}
targets share label semantics with the test subtask; \emph{indirect}
targets share visual primitives or reasoning style but no
label-level overlap. The text-only general mode and the
Relationships domain are not directly targeted by any family, which
is consistent with Relationships remaining among the weaker domains
after training.

\begin{table}[h]
\caption{Mapping from the eight synthetic training-task families to
PhysBench domains. ``Cont.''~= continuous numeric target;
``Cat.''~= categorical free-text target.}
\label{tab:family-map}
\centering
\footnotesize
\setlength{\tabcolsep}{4pt}
\begin{tabular}{lll}
\toprule
Training family & Type & PhysBench mapping \\
\midrule
Time-to-collision      & Cont. & Dynamics (direct) \\
Trajectory             & Cont. & Dynamics (direct) \\
Stability              & Cat.  & Property (direct); \\
                       &       & \quad attribute (indirect) \\
Mass/size compare      & Cat.  & Property (direct) \\
Fluid viscosity        & Cat.  & Dynamics/Property (direct) \\
Fluid level            & Cat.  & Dynamics/Property (direct) \\
Fluid direction        & Cat.  & Dynamics (direct); \\
                       &       & \quad Relations:motion (indirect) \\
Count/viewpoint        & Cat.  & Property:number, \\
                       &       & \quad Scene:viewpoint (direct) \\
\bottomrule
\end{tabular}
\end{table}

\subsection{Evaluation Protocol}
\label{sec:appendix-eval}

All PhysBench Test numbers use the full $n{=}9{,}786$ item set
across four domains (Property, Relationships, Scene, Dynamics) and
three modes (image-only, image\&video, text-only ``general''), each
item a 4-way multiple-choice question. Unless stated otherwise we
decode at temperature $0$ with a $512$-token cap and score with the
official PhysBench last-letter A/B/C/D extractor; the strict
extractor variant used for the parser-sensitivity analysis is
described in \S\ref{sec:appendix-rescue}. ScienceQA-Physics uses the
vision-essential subset ($n{=}425$, $\geq 1$ image). For proportions
we report Wilson 95\% confidence intervals~\cite{wilson1927}; for
the paired SFT-vs-GRPO comparison we use a matched-item McNemar test
(\S\ref{sec:grpo}); and for the ScienceQA contrast a
two-proportion $z$-test. No item, image, or question text from any
evaluation benchmark appears in the synthetic training corpus.

\subsection{Compute and Cost}
\label{sec:appendix-compute}

All training and inference run on the hosted Tinker LoRA
service~\cite{tinker2025}; we use no local GPU, and the exact
accelerator type is abstracted by the service. The backbone is
Qwen3-VL-30B-A3B-Instruct (a $30$B-parameter mixture-of-experts
model with $\sim 3$B active parameters); LoRA adapters are
$\sim 0.4$--$1.7\%$ of backbone parameters (rank $16$ for SFT,
rank $64$ for GRPO). Table~\ref{tab:compute} summarises the
per-stage step counts and wall-clock times; the three stages total
roughly $12$ wall-clock hours and under \$30 in hosted-API credits
($\$4$ to $\$5$ per single SFT epoch). Evaluation is billed
separately: a full PhysBench Test sweep ($n{=}9{,}786$, concurrency
$4$) costs approximately \$12 in hosted-API inference credits per
checkpoint.

\begin{table}[h]
\caption{Per-stage training cost. Wall-clock times are as reported by
the hosted service.}
\label{tab:compute}
\centering
\footnotesize
\setlength{\tabcolsep}{6pt}
\begin{tabular}{lccc}
\toprule
Stage & Steps & Wall time & LoRA rank \\
\midrule
SFT R1      & $751$ & $\sim 3.7$\,h & $16$ \\
SFT R2-redo & $644$ & $\sim 3.9$\,h & $16$ \\
GRPO R3     & $300$ & $\sim 4.5$\,h & $64$ \\
\midrule
Total       & ---   & $\sim 12$\,h  & --- \\
\bottomrule
\end{tabular}
\end{table}

\subsection{GRPO Hyperparameters}
\label{sec:appendix-grpo}

\begin{table}[h]
\caption{GRPO R3 hyperparameters.}
\label{tab:grpo-hp}
\centering
\small
\begin{tabular}{lc}
\toprule
LoRA rank / $\alpha$            & $64 / 32$ \\
Group size $G$                  & $4$ \\
Groups per batch                & $2$ \\
Sampling temperature            & $0.7$ \\
Max tokens                      & $768$ \\
Min completion tokens           & $20$ \\
KL penalty coefficient          & $0.04$ \\
Reward weight (physics)         & $0.95$ \\
Reward weight (format)          & $0.05$ \\
TTC reward decay                & $2.0$ \\
Trajectory reward decay         & $1.0$ \\
LR warmup steps                 & $50$ \\
LR min ratio                    & $0.1$ \\
Total optimisation steps        & $300$ \\
\bottomrule
\end{tabular}
\end{table}

GRPO R3 was trained with the configuration in
Table~\ref{tab:grpo-hp}. We resume from the SFT R2-redo
checkpoint on a corrected
$1{,}200$-scene curriculum: $300$ static-image scenes (counting,
viewpoint, manipulation) and $900$ video scenes (TTC, trajectory,
stability, fluid, manipulation, throwing). Prompts use the same
free-text \texttt{<answer>...</answer>} schema as SFT (no MCQ
re-wrapping). Total wall time is approximately $4.5$ hours.

\begin{figure}[h]
\centering
\includegraphics[width=\linewidth]{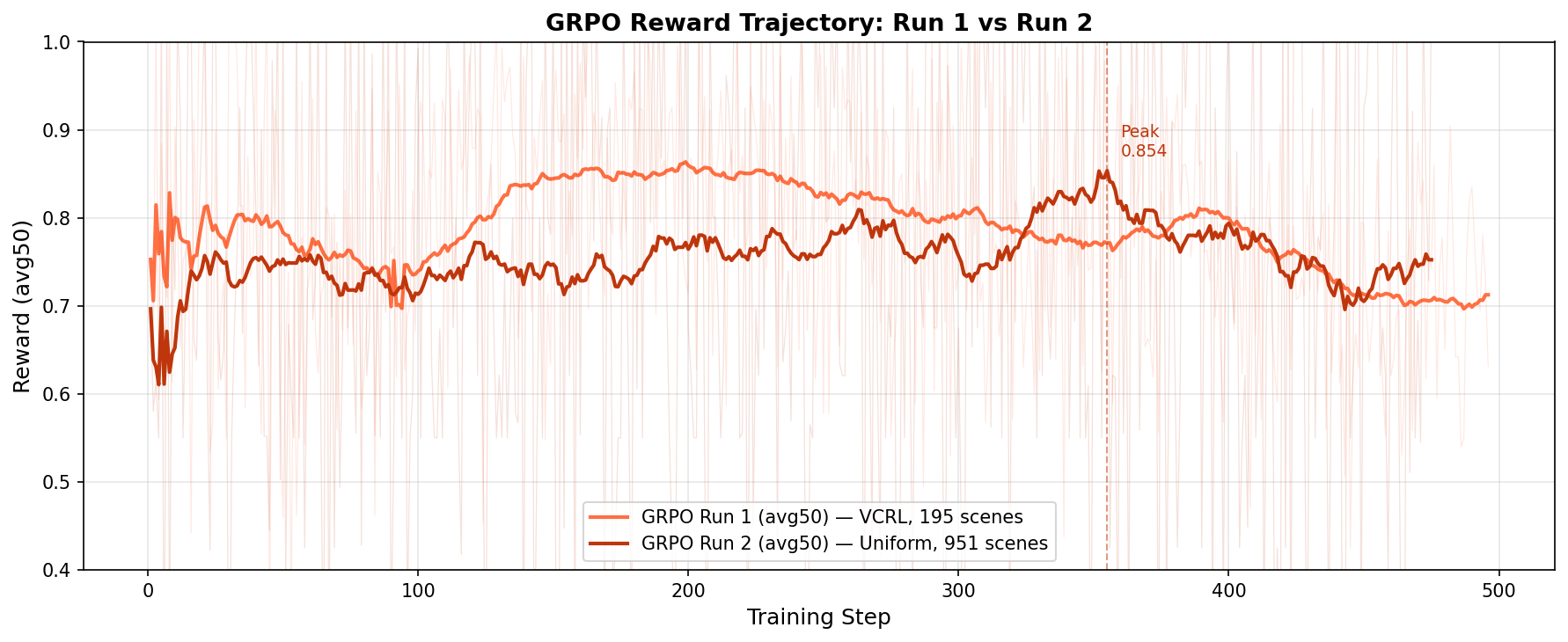}
\caption{GRPO R3 mean reward per step (raw and 50-step exponential
moving average, EMA), compared
to the earlier Run~2 trace on uncorrected data. The corrected curriculum stays
above the Run~2 baseline throughout training; the variance reduction
visible after step $\sim$150 corresponds to the model converging on a
short MCQ-letter answer style for the categorical sub-batch.}
\label{fig:grpo_reward}
\end{figure}

\begin{figure}[h]
\centering
\includegraphics[width=\linewidth]{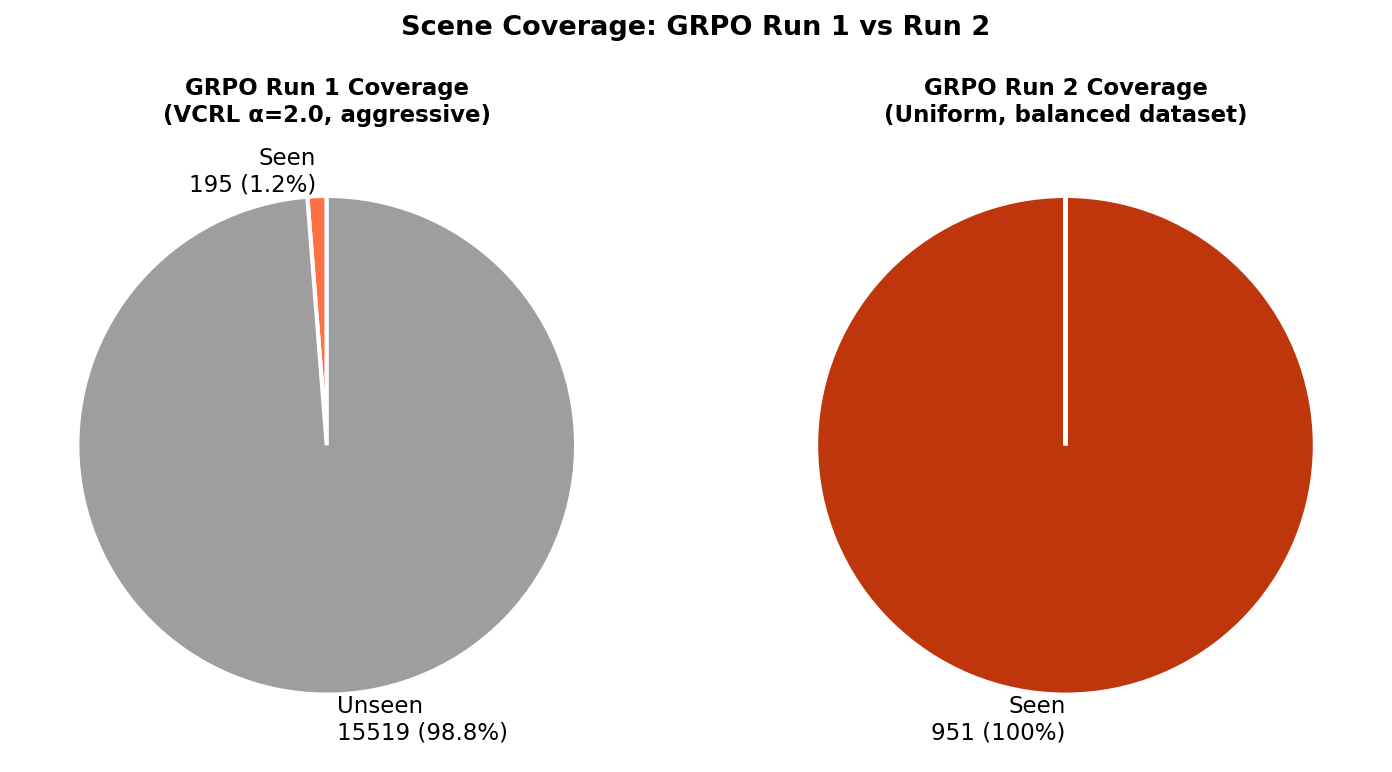}
\caption{GRPO scene coverage. \emph{Left:} an early
variance-conditioned (VCRL, $\alpha{=}2$) sampler concentrated
rollouts on $195/15{,}714$ scenes ($1.2\%$). \emph{Right:} a uniform
balanced sampler over $951$ scenes (used for the Run~2
data-fidelity probe and as the precursor to R3). The reported R3
model trains on a re-balanced $1{,}200$-scene curriculum
($300$ static-image $+$ $900$ video) chosen to mirror the
PhysBench mode mix.}
\label{fig:grpo_coverage}
\end{figure}

\subsection{Output-Parser Sensitivity}
\label{sec:appendix-rescue}

\begin{table}[!t]
\caption{Output-parser rescue on PhysBench Test (full
$n{=}9{,}786$). Same model outputs, only the extractor differs.}
\label{tab:rescue}
\centering
\small
\begin{tabular}{lccc}
\toprule
Checkpoint  & Standard & Strict & $\Delta$ \\
\midrule
Baseline    & 40.71 & 20.92 & $-19.79$ \\
SFT R1      & 47.51 & \textbf{48.24} & $+0.74$ \\
SFT R2-redo & 47.64 & \textbf{48.88} & $+1.24$ \\
GRPO R3     & 47.72 & 47.66 & $-0.06$ \\
\bottomrule
\end{tabular}
\end{table}

The standard PhysBench MCQ extractor selects the \emph{last}
standalone capital letter in the response (regex
\texttt{\textbackslash b[A-D]\textbackslash b}, last match). For
SFT outputs of the form ``\texttt{B. a small cyan ball}'' the
trailing ``\texttt{a}'' (uppercased to ``A'') is preferred over
the intended leading ``B'', producing a spurious miss.
Table~\ref{tab:rescue} compares the official last-letter extractor
to a strict alternative that prefers a leading-position option
letter, and otherwise prefers an explicit ``\texttt{Answer: X}'' or
``\texttt{X.}'' anchor, on identical model outputs.

The strict extractor is not a universally better scorer:
on the baseline it discards last-letter answers the model
accidentally produces in the right position. On the SFT
checkpoints, the model emits a leading option letter often
enough that the strict extractor recovers approximately
$0.7$--$1.2$pp. GRPO R3 remains nearly flat ($-0.06$pp),
consistent with its slight response-length re-expansion
(Table~\ref{tab:cot}).

\subsection{Dataset Samples}
\label{sec:appendix-samples}

\begin{figure}[!t]
\centering
\setlength{\tabcolsep}{1pt}
\renewcommand{\arraystretch}{0.5}
\begin{tabular}{ccc}
\includegraphics[width=0.30\linewidth]{figures/samples/mujoco_ttc_frame0.png} &
\includegraphics[width=0.30\linewidth]{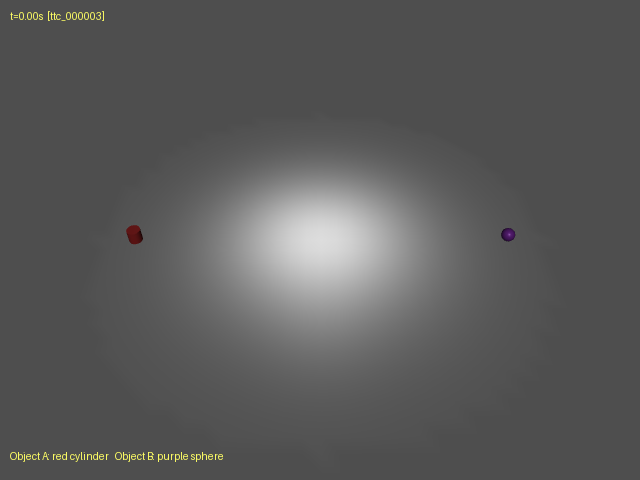} &
\includegraphics[width=0.30\linewidth]{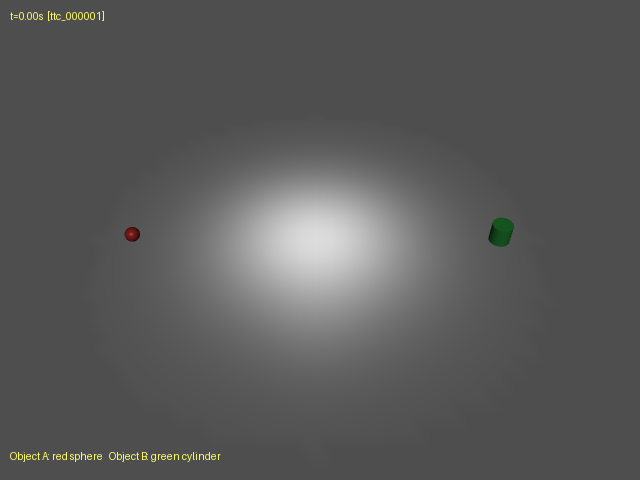} \\
\multicolumn{3}{c}{\footnotesize (a) Time-to-collision (TTC)}\\[2pt]
\includegraphics[width=0.30\linewidth]{figures/samples/mujoco_trajectory_frame0.png} &
\includegraphics[width=0.30\linewidth]{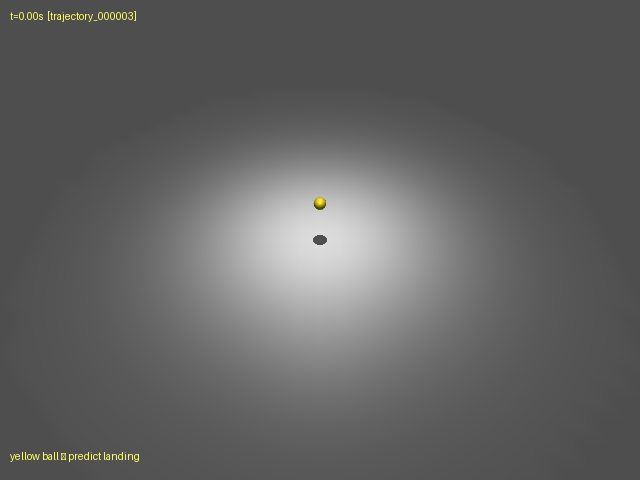} &
\includegraphics[width=0.30\linewidth]{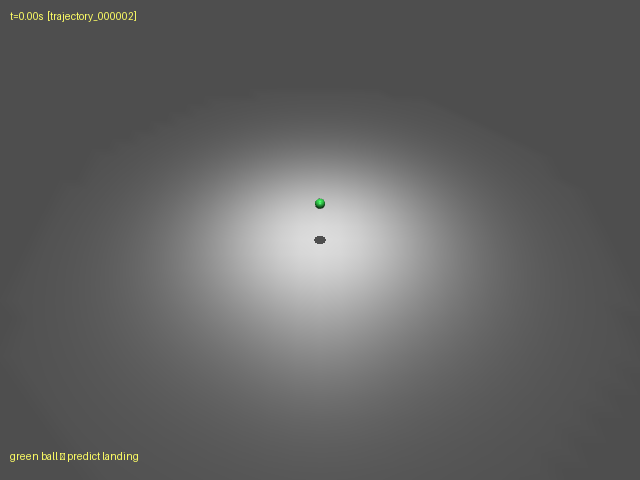} \\
\multicolumn{3}{c}{\footnotesize (b) Projectile trajectory}\\[2pt]
\includegraphics[width=0.30\linewidth]{figures/samples/mujoco_stability.png} &
\includegraphics[width=0.30\linewidth]{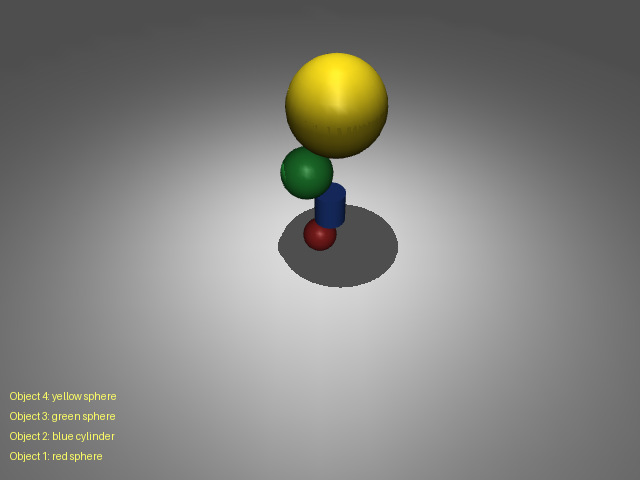} &
\includegraphics[width=0.30\linewidth]{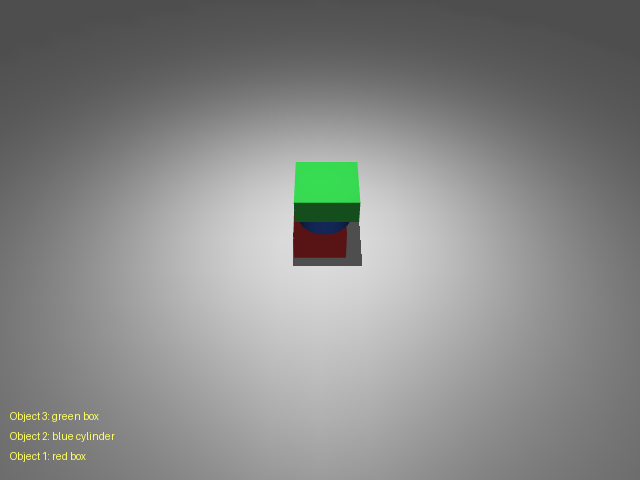} \\
\multicolumn{3}{c}{\footnotesize (c) Pile stability}\\
\end{tabular}
\caption{MuJoCo training scenes used in SFT R1: time-to-collision,
projectile trajectory, and pile stability. Each scene is rendered as
an $8$-frame rollout; first frame shown.}
\label{fig:mujoco_grid}
\end{figure}

\begin{figure}[!t]
\centering
\setlength{\tabcolsep}{1pt}
\renewcommand{\arraystretch}{0.5}
\begin{tabular}{ccc}
\includegraphics[width=0.30\linewidth]{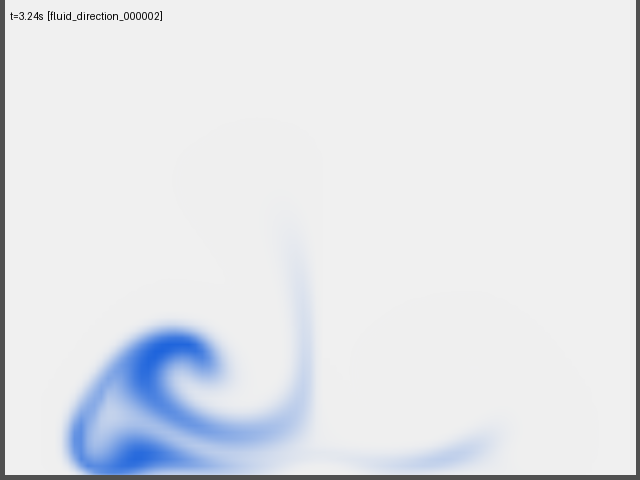} &
\includegraphics[width=0.30\linewidth]{figures/samples/phiflow_corrected/dir_left.png} &
\includegraphics[width=0.30\linewidth]{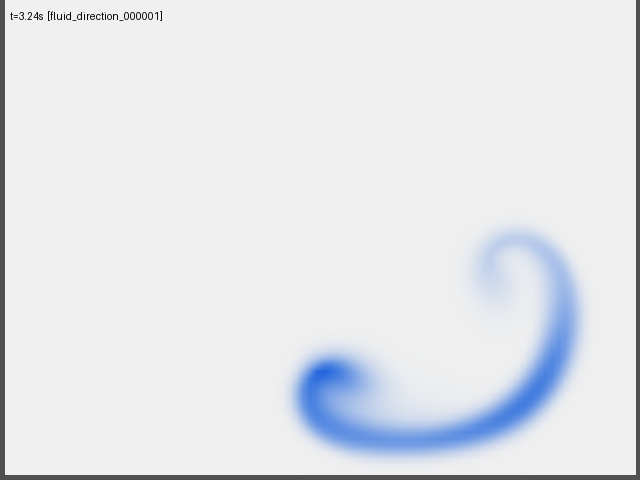} \\
\multicolumn{3}{c}{\footnotesize (a) Fluid direction}\\[2pt]
\includegraphics[width=0.30\linewidth]{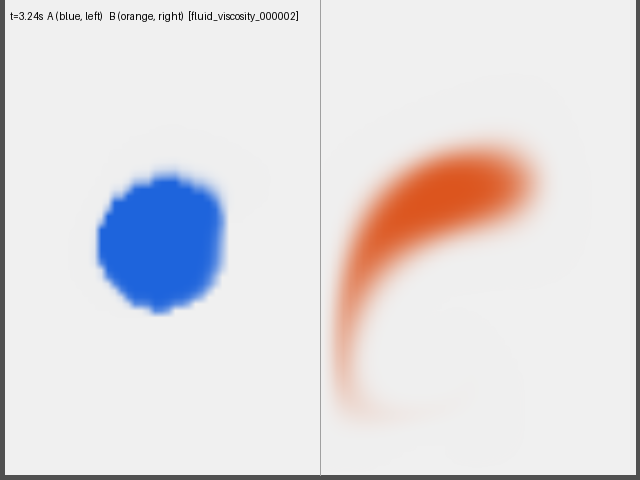} &
\includegraphics[width=0.30\linewidth]{figures/samples/phiflow_corrected/visc_high.png} &
\includegraphics[width=0.30\linewidth]{figures/samples/phiflow_corrected/level_high.png} \\
\multicolumn{3}{c}{\footnotesize (b) Viscosity (low / high) and fluid level (high)}\\
\end{tabular}
\caption{PhiFlow training scenes used in SFT R2-redo: flow direction,
viscosity comparison, and fluid level. Rendered top-down at
$256{\times}256$ via particle deposition + Gaussian density filter
($\sigma=7$ px).}
\label{fig:phiflow_grid}
\end{figure}

\begin{figure}[!t]
\centering
\setlength{\tabcolsep}{1pt}
\renewcommand{\arraystretch}{0.5}
\begin{tabular}{ccc}
\includegraphics[width=0.30\linewidth]{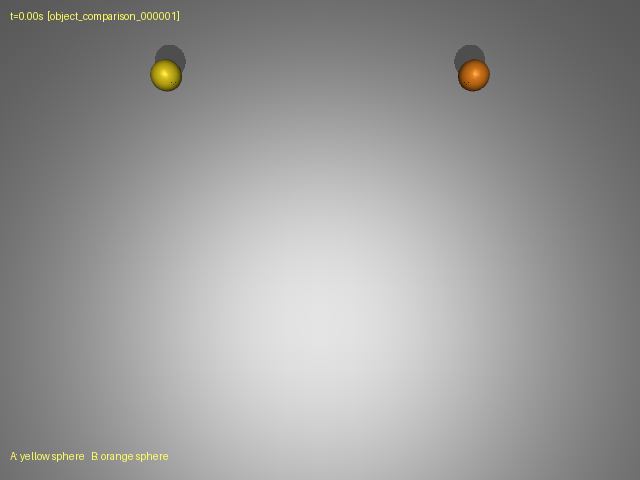} &
\includegraphics[width=0.30\linewidth]{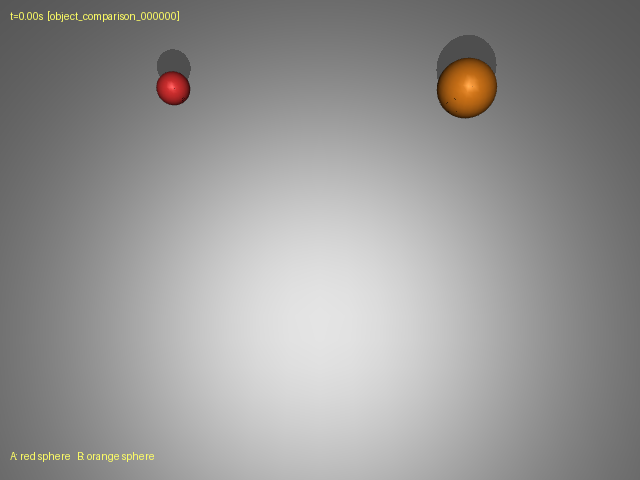} &
\includegraphics[width=0.30\linewidth]{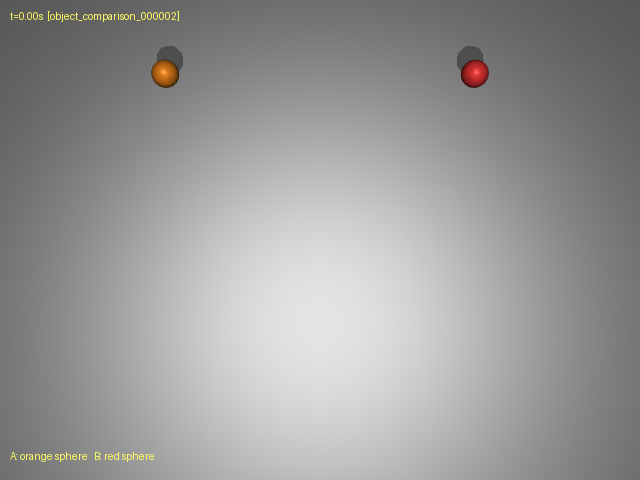} \\
\multicolumn{3}{c}{\footnotesize (a) Object comparisons: heavier, larger, bouncier}\\[2pt]
\includegraphics[width=0.30\linewidth]{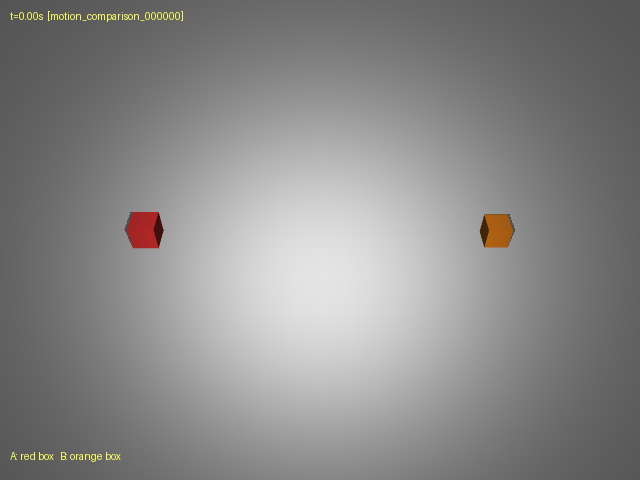} &
\includegraphics[width=0.30\linewidth]{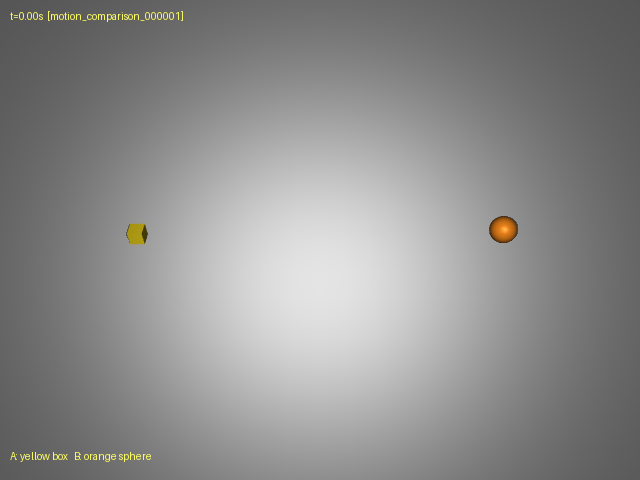} &
\includegraphics[width=0.30\linewidth]{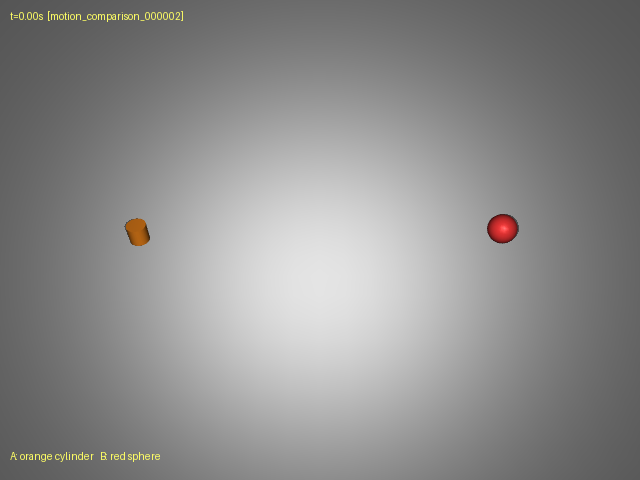} \\
\multicolumn{3}{c}{\footnotesize (b) Motion comparisons: faster, higher, farther}\\
\end{tabular}
\caption{Categorical comparison scenes used in SFT R2-redo (object
mass/size/elasticity and motion magnitude). The model is asked to
identify the correct object from a short free-text answer
(e.g.\ \texttt{<answer>red</answer>}); ground truth is read directly
from the simulator state.}
\label{fig:compare_grid}
\end{figure}

\begin{figure}[!t]
\centering
\setlength{\tabcolsep}{1pt}
\renewcommand{\arraystretch}{0.5}
\begin{tabular}{cccc}
\includegraphics[width=0.22\linewidth]{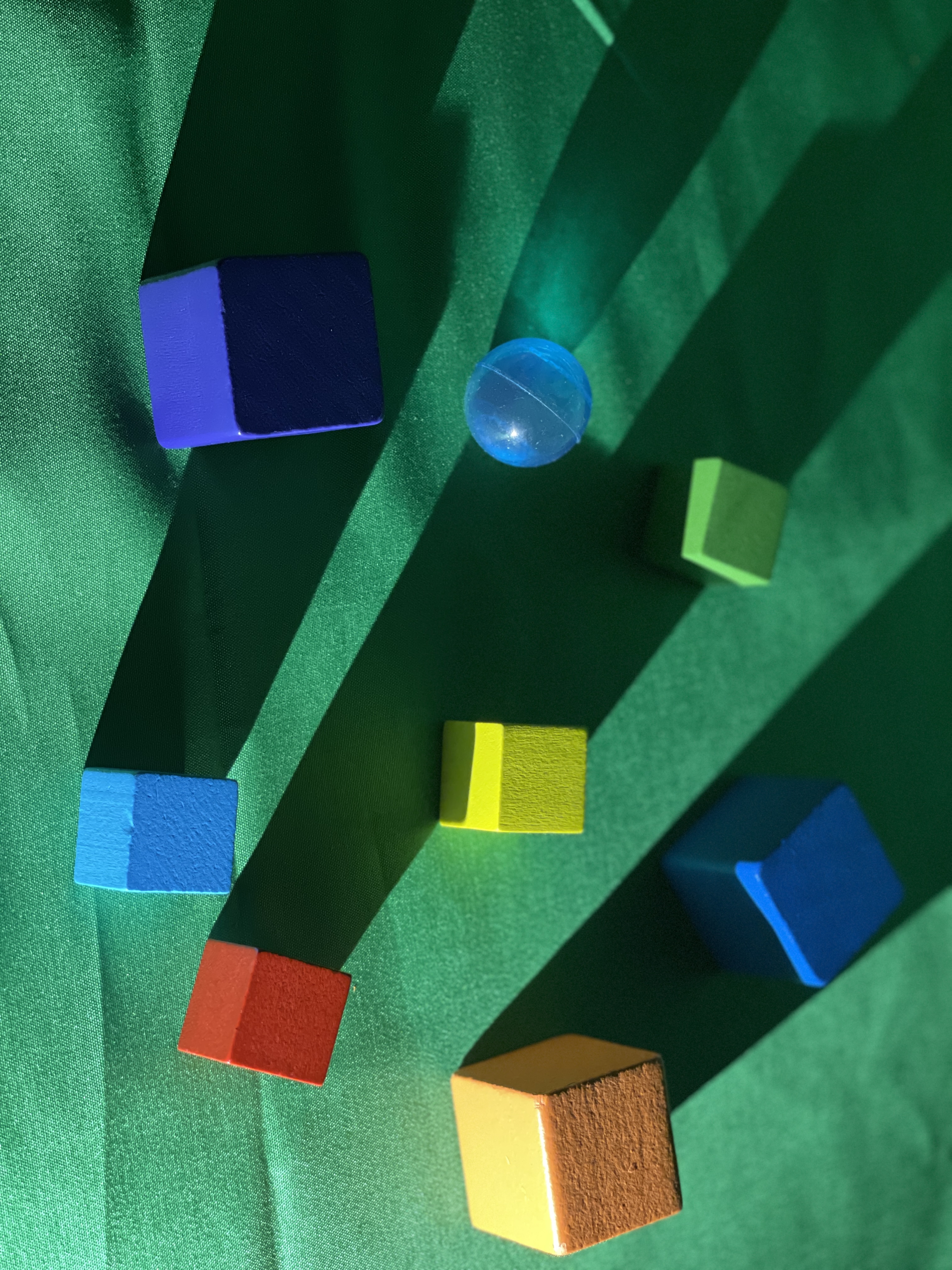} &
\includegraphics[width=0.22\linewidth]{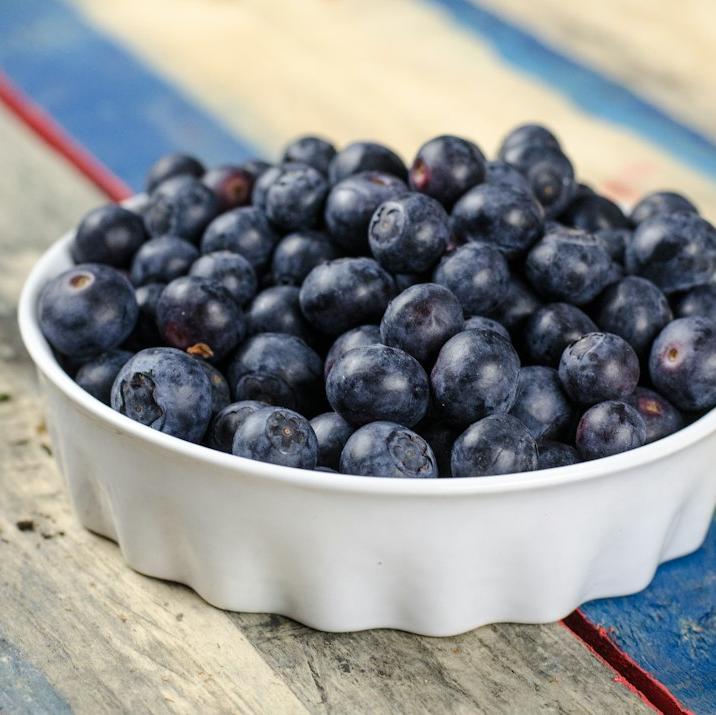} &
\includegraphics[width=0.22\linewidth]{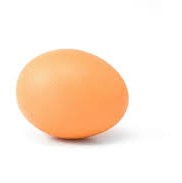} &
\includegraphics[width=0.22\linewidth]{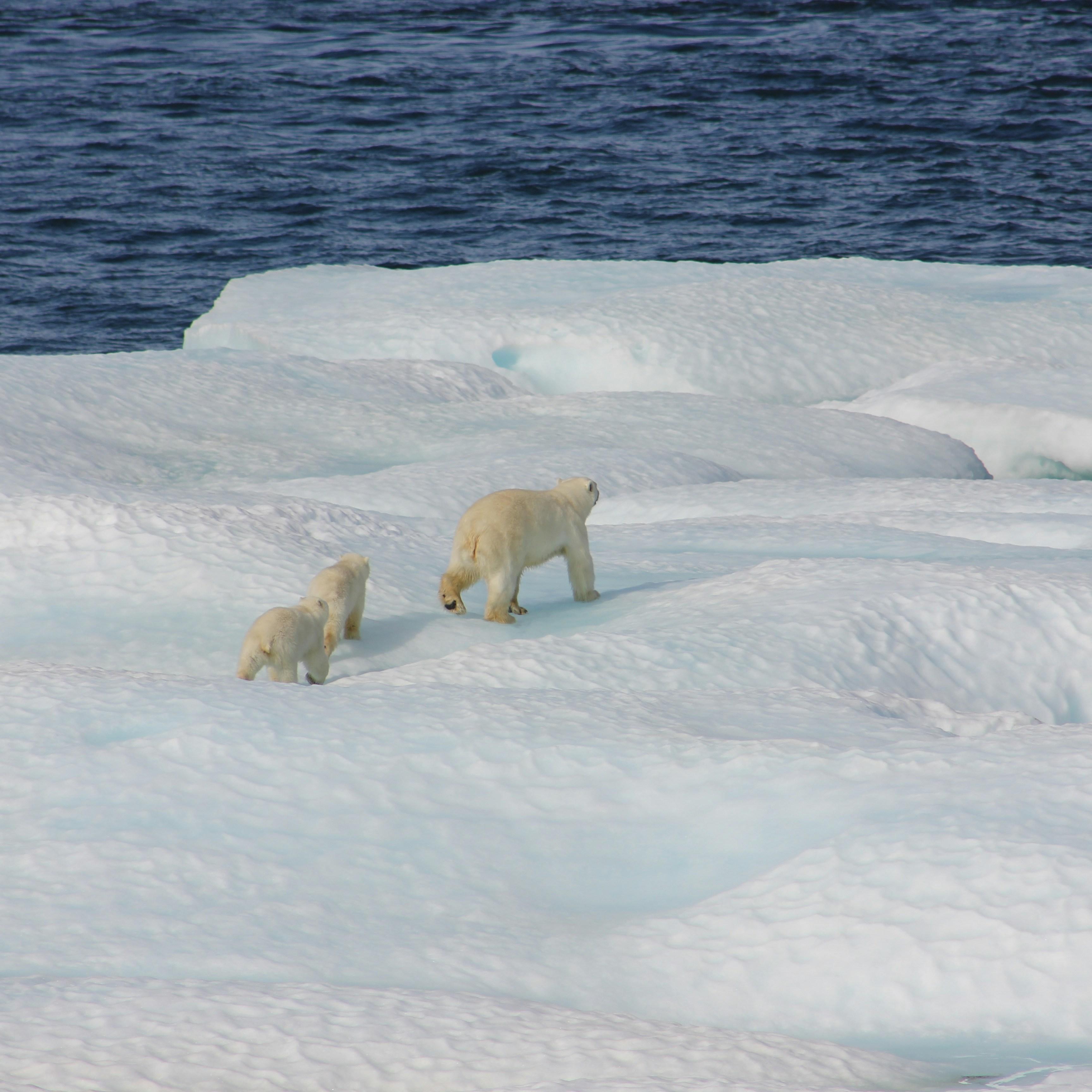} \\
\multicolumn{4}{c}{\footnotesize (a) \textbf{Property}: attribute, colour, mass, number}\\[2pt]
\includegraphics[width=0.22\linewidth]{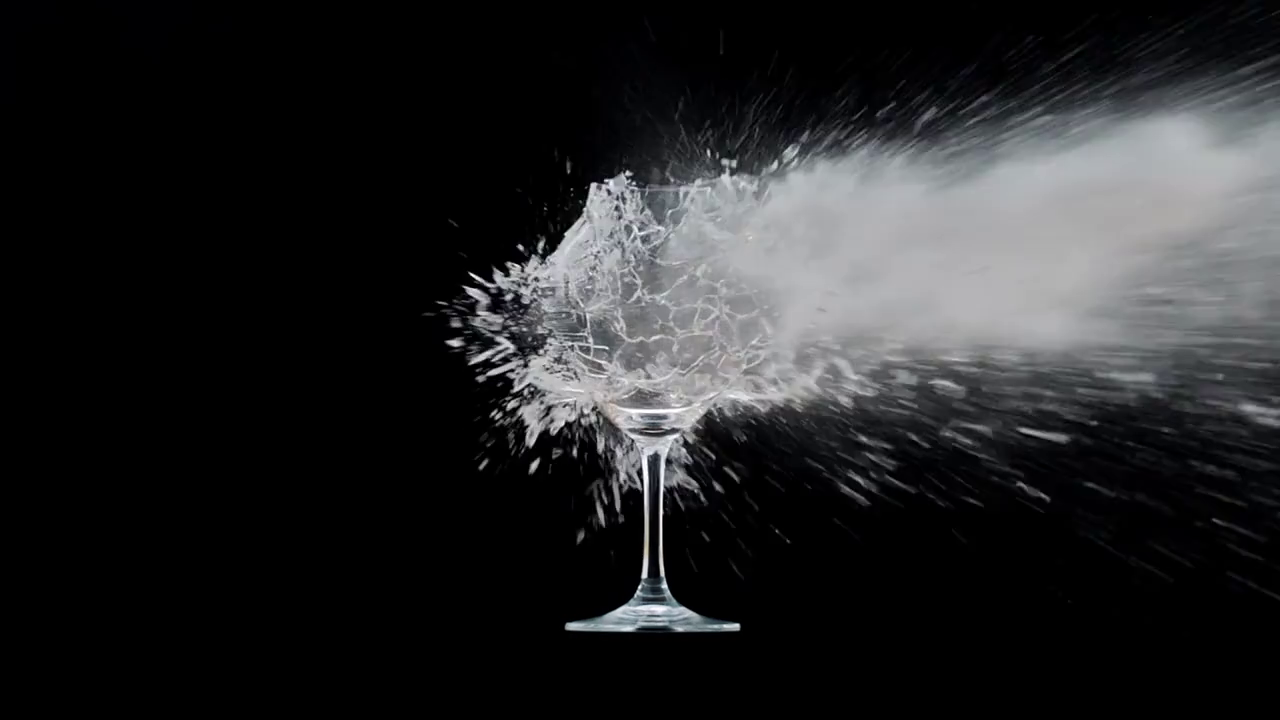} &
\includegraphics[width=0.22\linewidth]{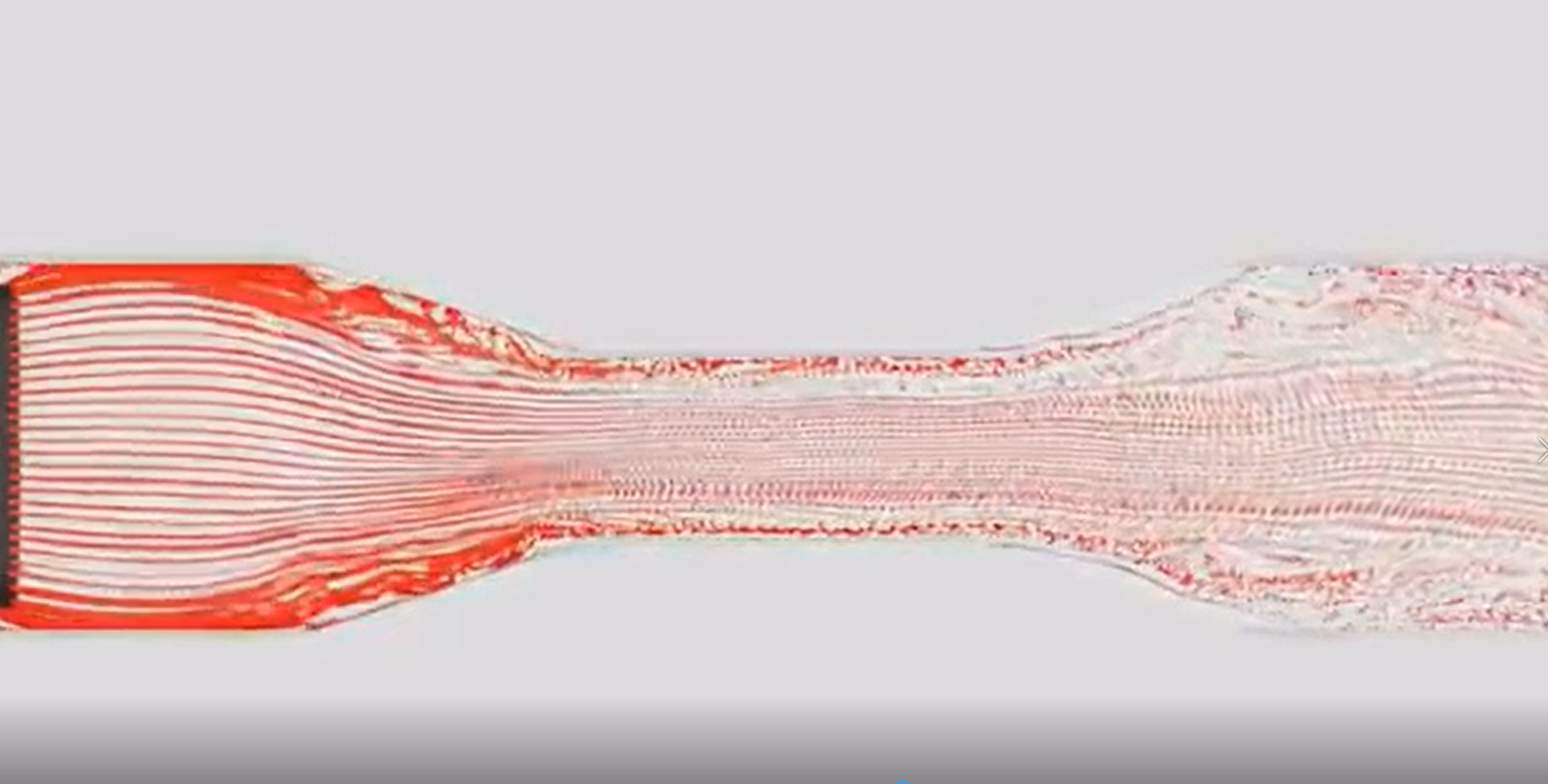} &
\includegraphics[width=0.22\linewidth]{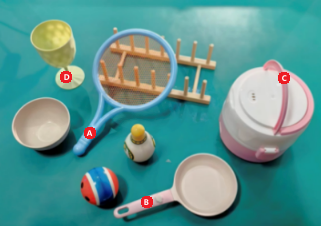} &
\includegraphics[width=0.22\linewidth]{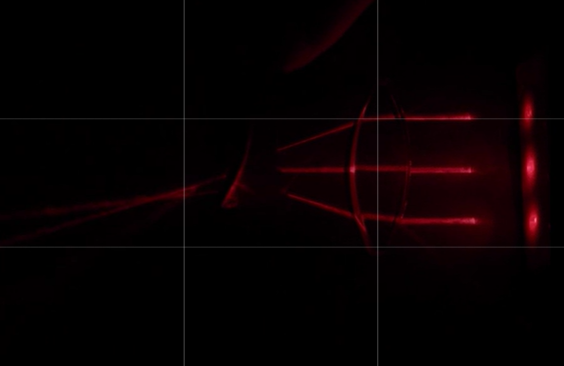} \\
\multicolumn{4}{c}{\footnotesize (b) \textbf{Dynamics}: collision, fluid, manipulation, others}\\[2pt]
\includegraphics[width=0.22\linewidth]{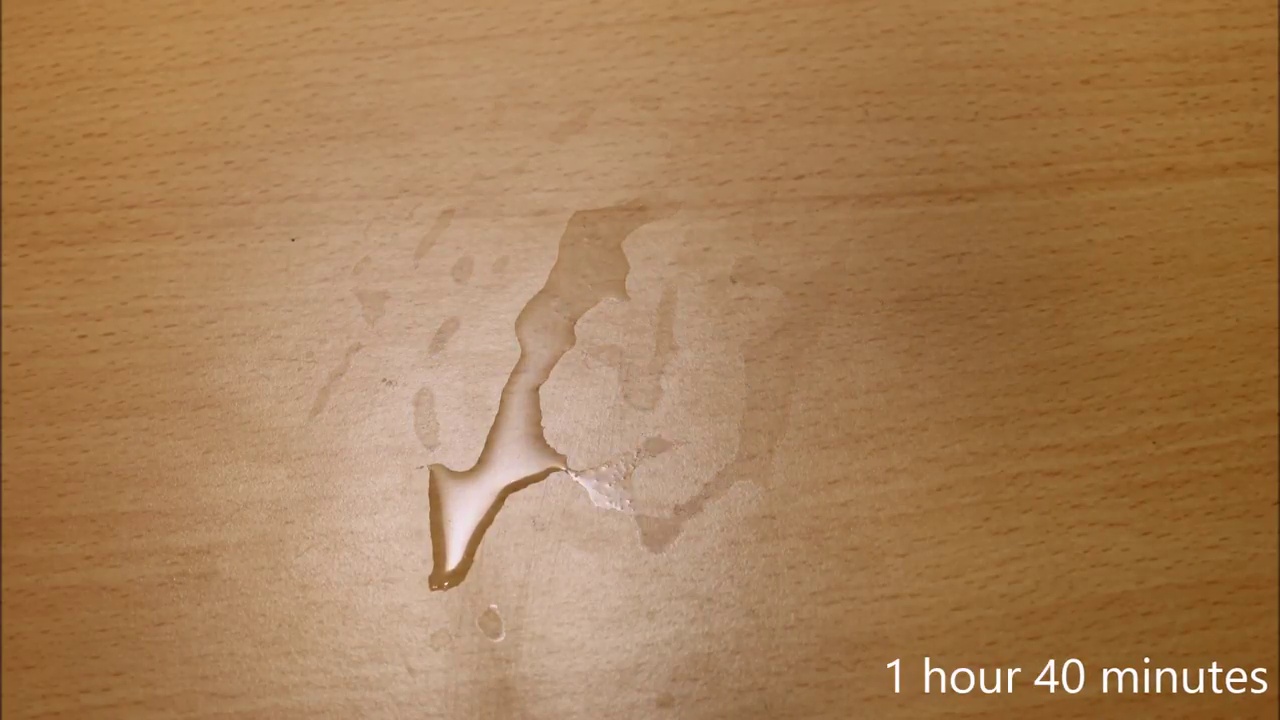} &
\includegraphics[width=0.22\linewidth]{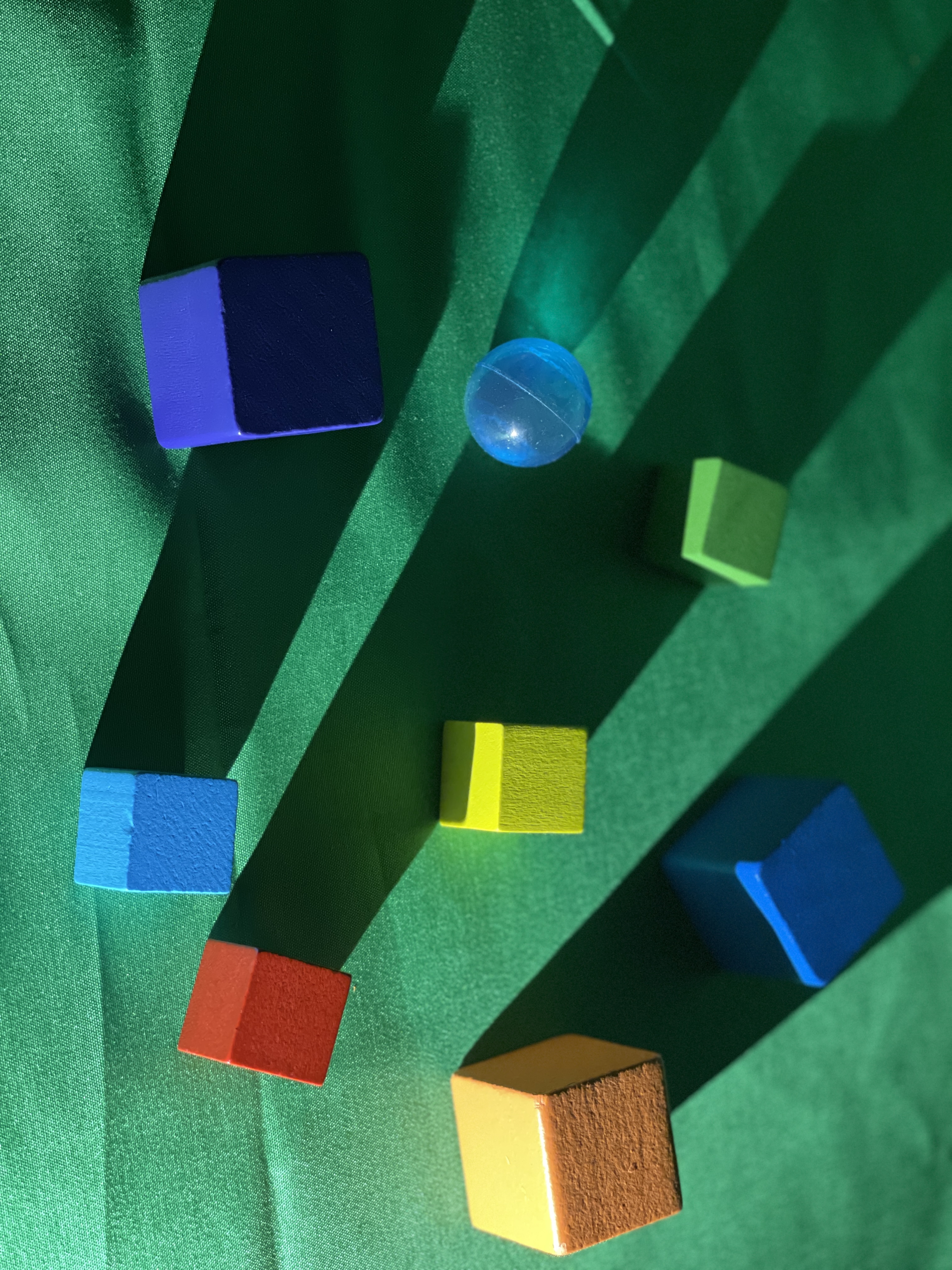} &
\includegraphics[width=0.22\linewidth]{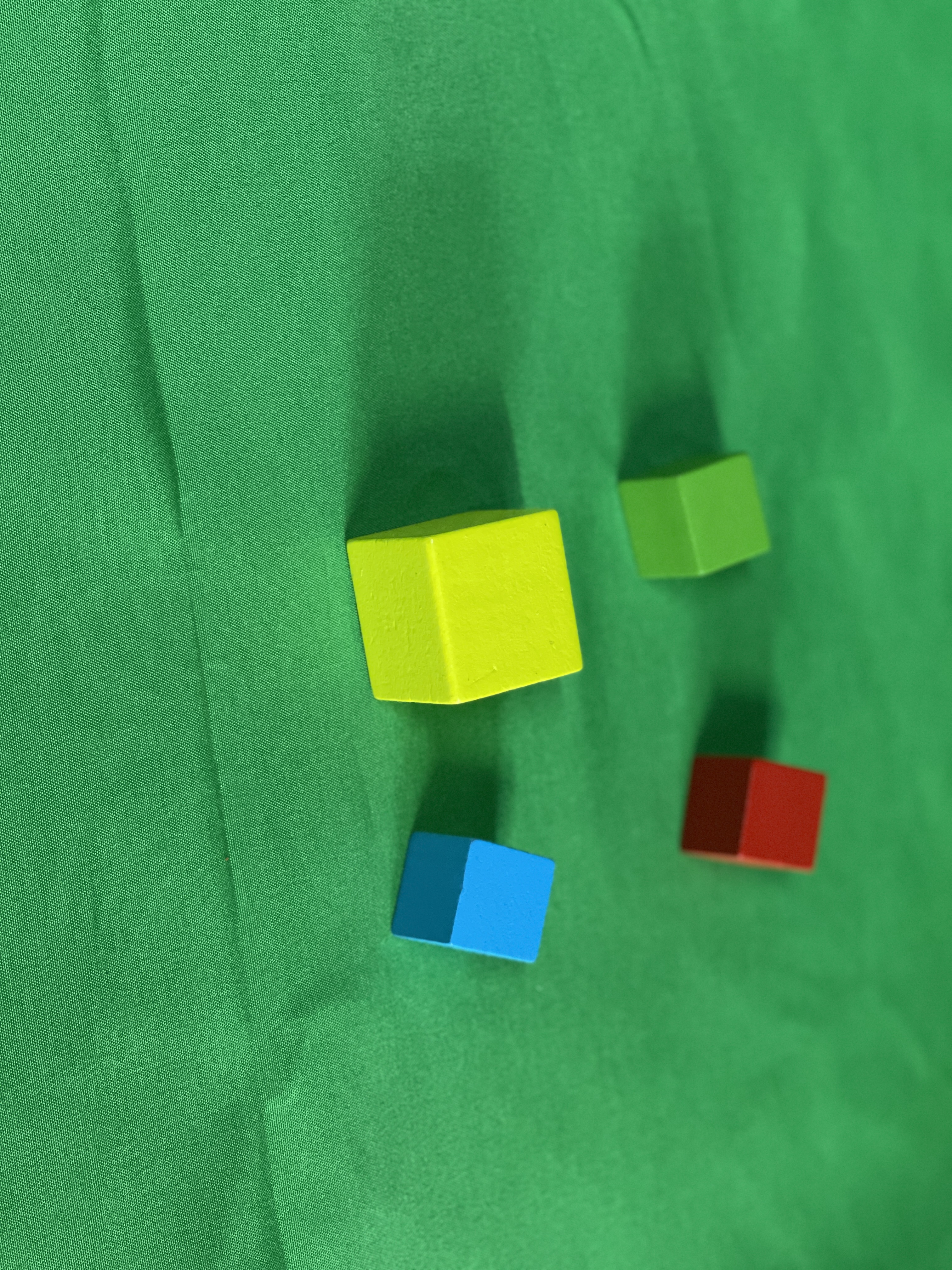} &
\includegraphics[width=0.22\linewidth]{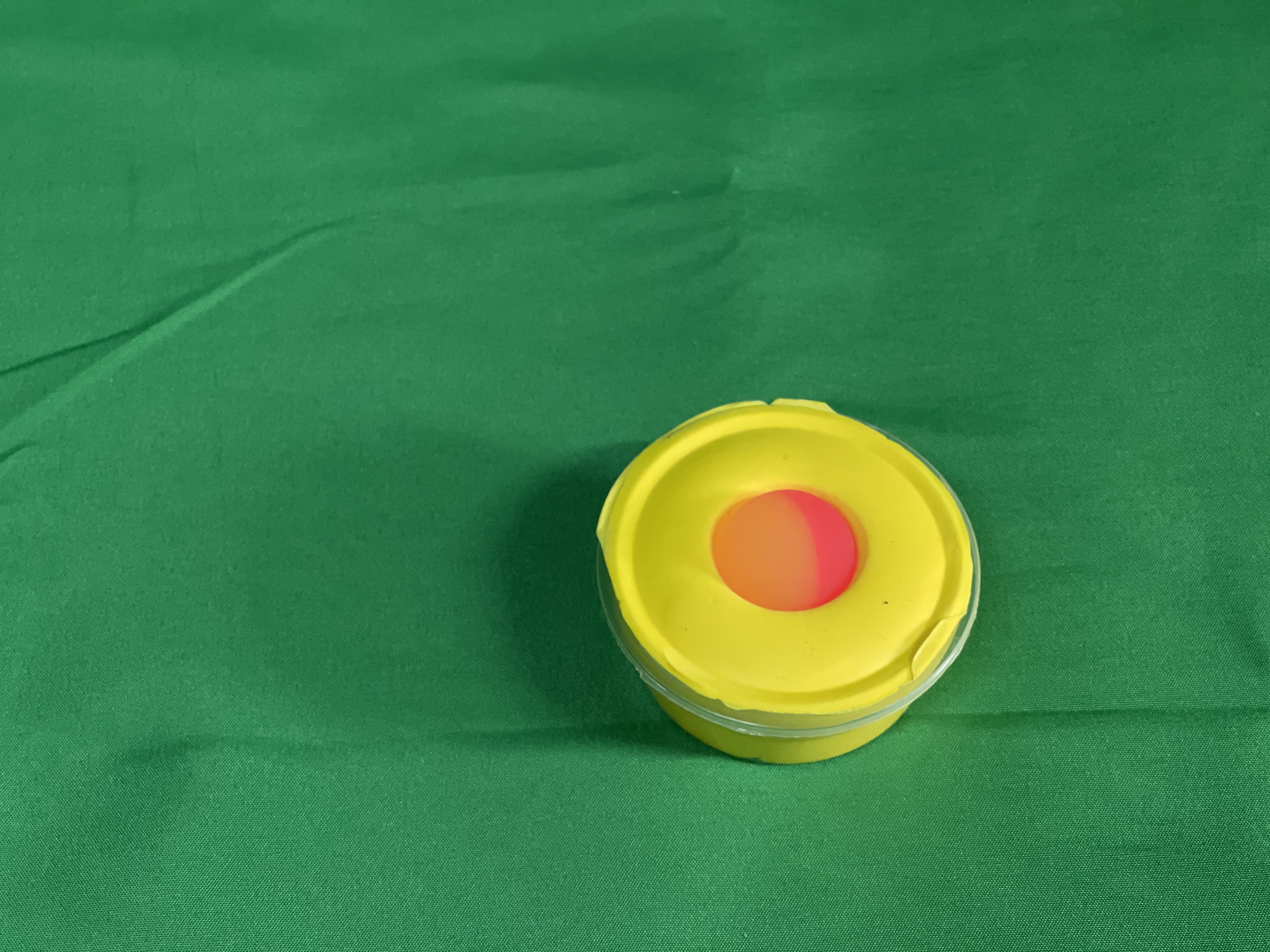} \\
\multicolumn{4}{c}{\footnotesize (c) \textbf{Scene} and \textbf{Relationships}}\\
\end{tabular}
\caption{PhysBench Test scenes spanning all four task domains.
Each item poses a 4-way MCQ. Our training distribution overlaps
Property, Dynamics, and Scene; Relationships is not directly represented in
our training data and remains among the weaker domains.}
\label{fig:physbench_grid}
\end{figure}

\begin{figure}[!t]
\centering
\setlength{\tabcolsep}{1pt}
\renewcommand{\arraystretch}{0.5}
\begin{tabular}{cc}
\includegraphics[width=0.42\linewidth]{figures/samples/mujoco_ttc2_frame0.png} &
\includegraphics[width=0.42\linewidth]{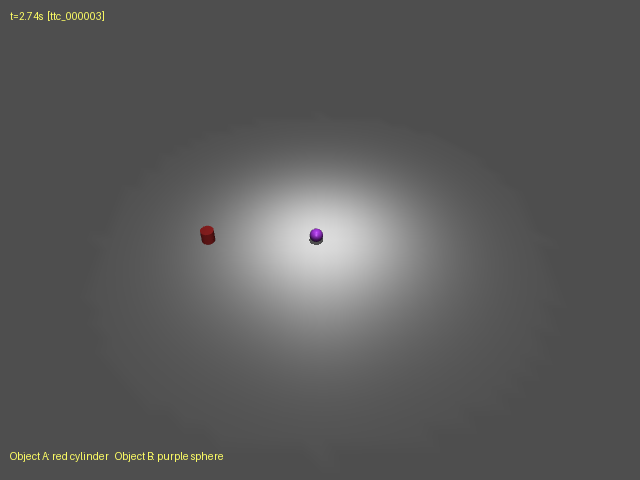} \\
\multicolumn{2}{c}{\footnotesize (a) TTC: first frame (left) vs.\ near-contact frame (right)}\\[2pt]
\includegraphics[width=0.42\linewidth]{figures/samples/mujoco_trajectory2_frame0.png} &
\includegraphics[width=0.42\linewidth]{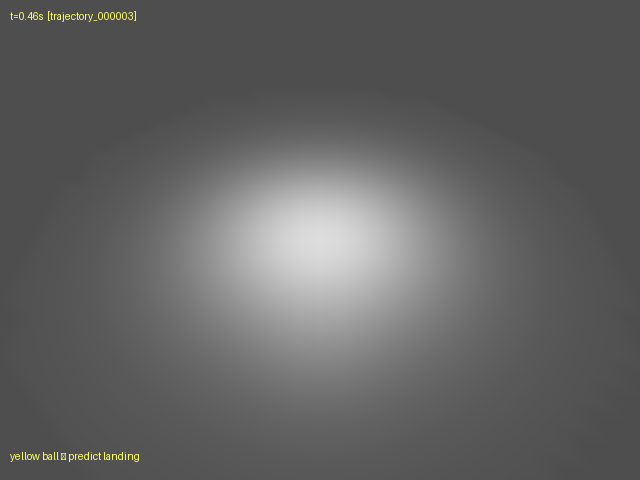} \\
\multicolumn{2}{c}{\footnotesize (b) Trajectory: launch (left) vs.\ mid-flight (right)}\\
\end{tabular}
\caption{Temporal structure of MuJoCo training rollouts. Each scene
is presented to the model as an $8$-frame video; here we show two
frames from a single time-to-collision scene (top) and a single
projectile-trajectory scene (bottom) to illustrate the motion the
model must reason over. Ground-truth targets (collision time,
landing position) are read directly from simulator state.}
\label{fig:rollout_frames}
\end{figure}

\begin{figure}[!t]
\centering
\setlength{\tabcolsep}{1pt}
\renewcommand{\arraystretch}{0.5}
\begin{tabular}{cc}
\includegraphics[width=0.42\linewidth]{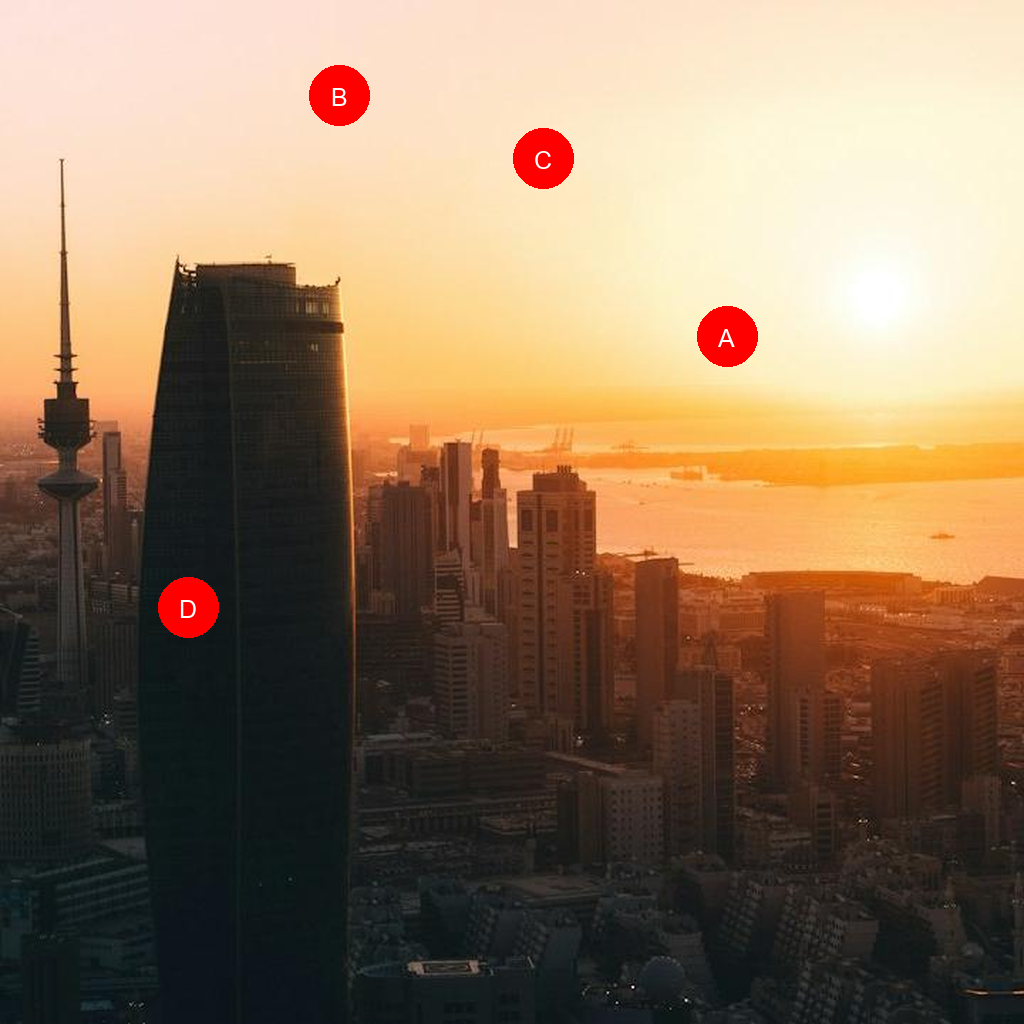} &
\includegraphics[width=0.42\linewidth]{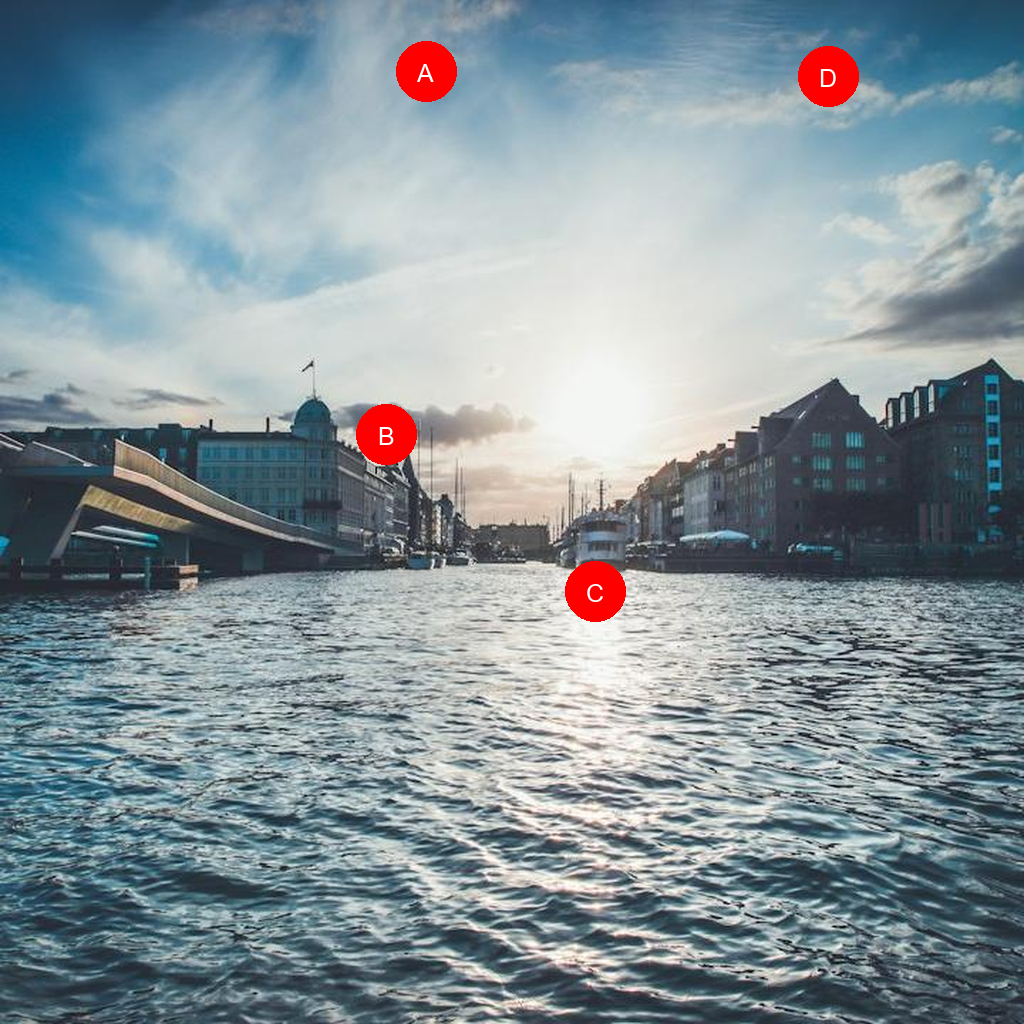} \\
\multicolumn{2}{c}{\footnotesize (a) depth \qquad (b) distance}\\[2pt]
\includegraphics[width=0.42\linewidth]{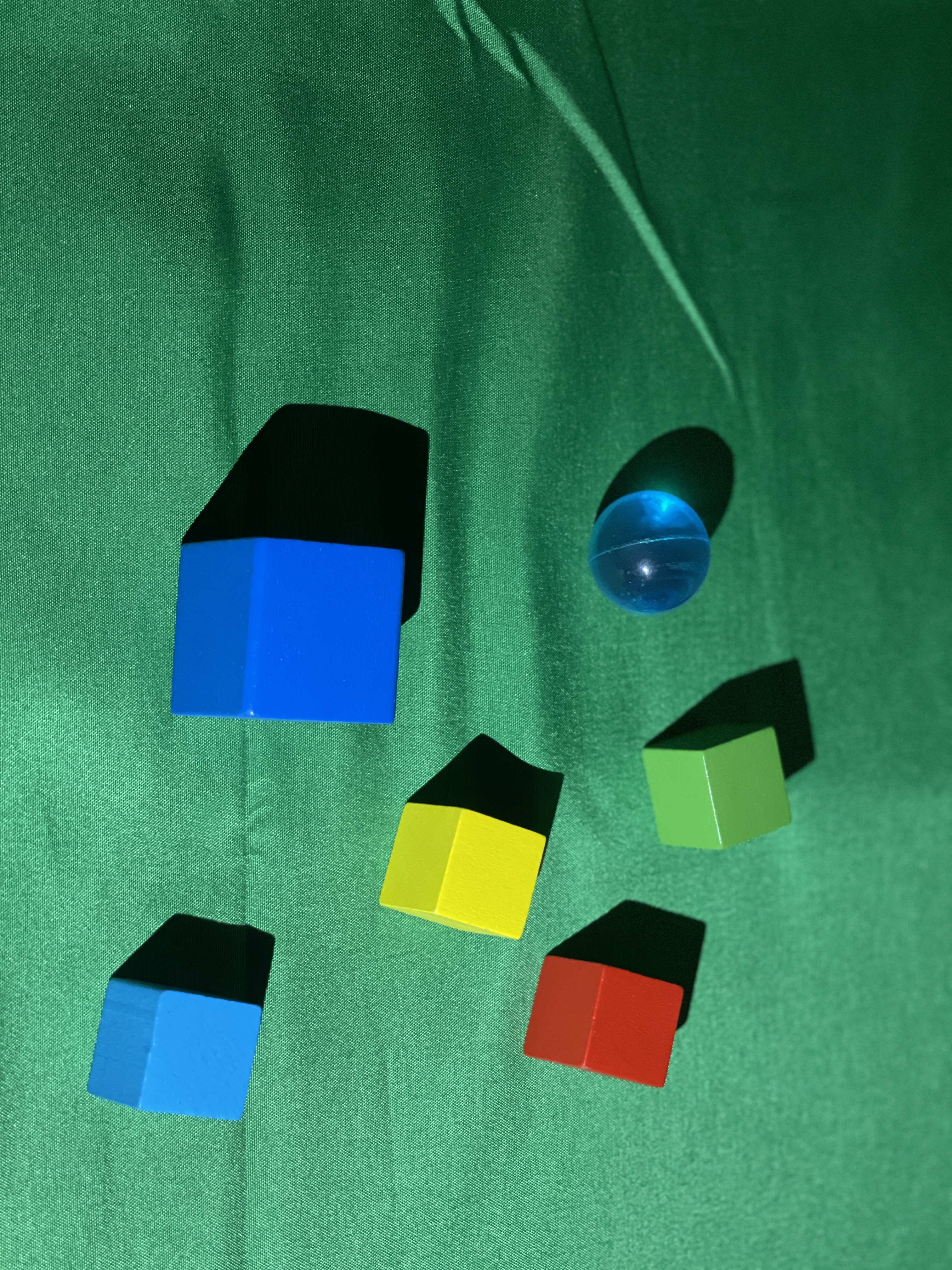} &
\includegraphics[width=0.42\linewidth]{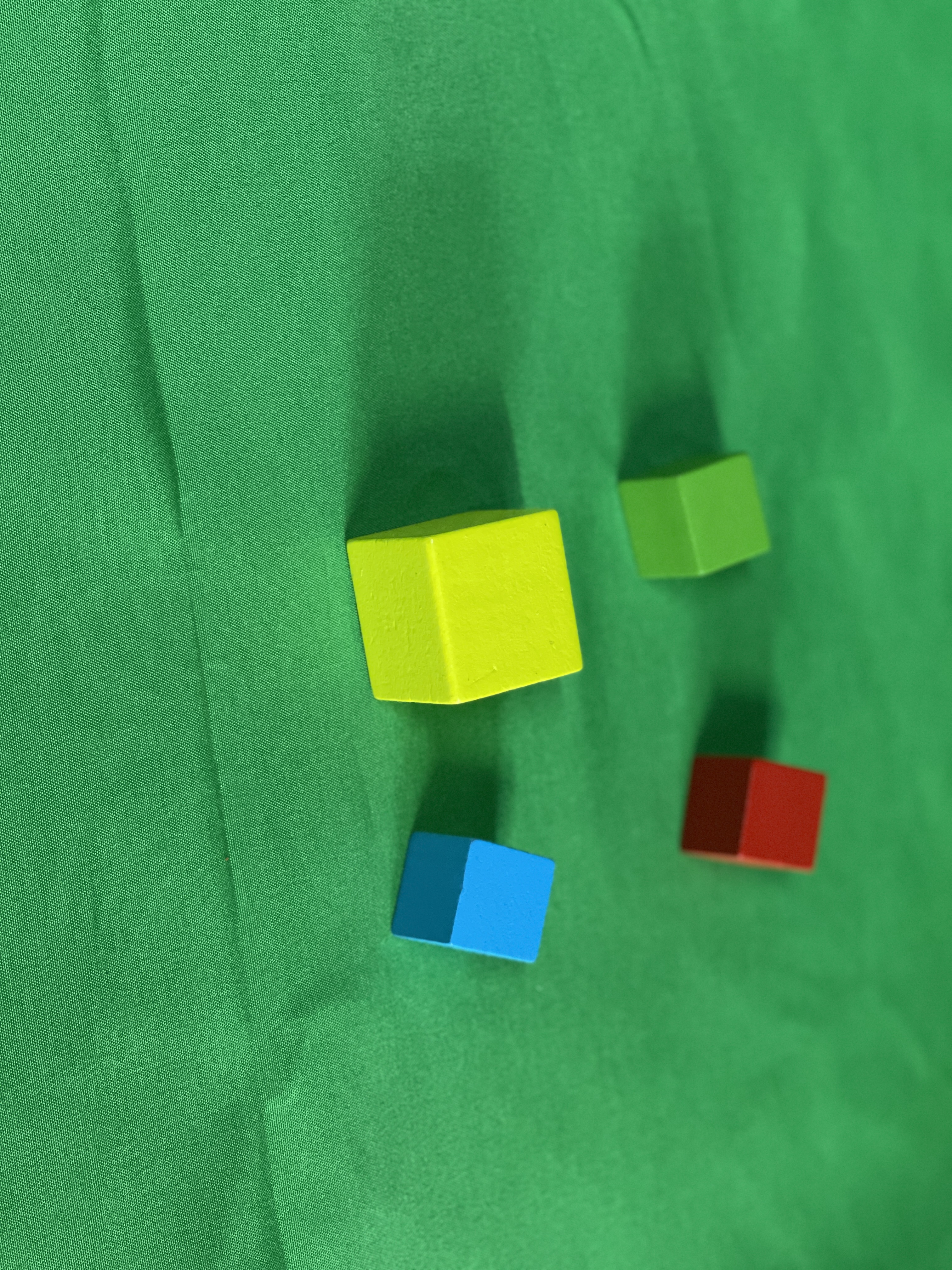} \\
\multicolumn{2}{c}{\footnotesize (c) location \qquad (d) size}\\
\end{tabular}
\caption{PhysBench \textbf{Relationships} test scenes (depth,
distance, location, size). This domain has no label-level overlap
with our synthetic training families and remains among the weaker
domains after training (\S\ref{sec:exp}); we include samples here to
illustrate the spatial-relational reasoning these items require.}
\label{fig:relationships_grid}
\end{figure}

We show representative scenes from each of the eight training-task
families: MuJoCo rollouts (Fig.~\ref{fig:mujoco_grid}), PhiFlow
fluid renders (Fig.~\ref{fig:phiflow_grid}), and categorical
comparison grids (Fig.~\ref{fig:compare_grid}). The temporal
structure of the video rollouts is illustrated in
Fig.~\ref{fig:rollout_frames}. The heterogeneous in-the-wild
PhysBench Test imagery used for evaluation is shown in
Fig.~\ref{fig:physbench_grid}, with additional samples from the
un-targeted Relationships domain in
Fig.~\ref{fig:relationships_grid}.

\end{document}